%% file: main.tex
\documentclass[10pt,a4paper]{article}
\usepackage{lv_monograph}
\usepackage{tikz}
\usepackage{fontawesome5}

\reviewnotesfalse
\internaltrackerfalse

\lvdoclabel{TECHNICAL REPORT}
\lvdate{DECEMBER 2026}
\lvmainbrand{Versal}
\lvtitle{Generalizable, Language-Steerable Control Across Every Robot}
\lvsubtitle{Grounded Pretraining, Dual-Camera TCP Control, and Agentic Dual System}
\lvauthors{\hyperref[sec:contributors]{LatentVerse Team}\textsuperscript{\hyperref[sec:contributors]{\color{lvteal}\dag}}\,{\normalfont\sffamily\sz{7.6}{10}\color{lvteal}\hyperref[sec:contributors]{[Contributors]}}}
\newcommand{\lviconBlog}{%
  \tikz[baseline=-1.9pt,line cap=round,line join=round,draw=lvslate,line width=0.52pt]{%
    \draw (0,0) circle (2.8pt);
    \draw (-2.8pt,0) -- (2.8pt,0);
    \draw (0,0) ellipse (1.35pt and 2.8pt);
  }%
}
\newcommand{\lviconAPI}{%
  \tikz[baseline=-1.9pt,line cap=round,line join=round,draw=lvslate,line width=0.54pt]{%
    \draw (-1.35pt,1.7pt) -- (-2.85pt,0) -- (-1.35pt,-1.7pt);
    \draw (1.35pt,1.7pt) -- (2.85pt,0) -- (1.35pt,-1.7pt);
    \draw (-0.55pt,-2.0pt) -- (0.55pt,2.0pt);
  }%
}
\newcommand{\lviconGitHub}{%
  \raisebox{-0.35pt}{\scalebox{0.84}{\color{lvslate}\faGithub}}%
}
\newcommand{\lviconScope}{%
  \tikz[baseline=-1.9pt,line cap=round,line join=round,draw=lvslate,line width=0.52pt]{%
    \draw[rounded corners=0.45pt] (-2.6pt,0.45pt) rectangle (-0.45pt,2.6pt);
    \draw[rounded corners=0.45pt] (0.45pt,0.45pt) rectangle (2.6pt,2.6pt);
    \draw[rounded corners=0.45pt] (-2.6pt,-2.6pt) rectangle (-0.45pt,-0.45pt);
    \draw[rounded corners=0.45pt] (0.45pt,-2.6pt) rectangle (2.6pt,-0.45pt);
  }%
}
\newcommand{\lvlinksep}{{\color{hair}\hspace{5.5pt}\rule[-1.4pt]{0.45pt}{7.2pt}\hspace{5.5pt}}}
\lvlinks{%
  \href{https://latentversetech.com/blog/versal.html}{\lviconBlog\kern2.8pt{\color{ink}Blog}}%
  \lvlinksep%
  \href{https://versal.latentversetech.com}{\lviconAPI\kern2.8pt{\color{ink}Versal API}}%
  \lvlinksep%
  \href{https://github.com/LatentVerseTech/Versal}{\lviconGitHub\kern2.8pt{\color{ink}GitHub}}%
  \lvlinksep%
  \href{https://github.com/LatentVerseTech/VersalScope}{\lviconScope\kern2.8pt{\color{ink}VersalScope}}%
}

\begin{document}
\makeLVtitle

\begin{lvabstract}
{
\setlength{\parindent}{0pt}
\setlength{\parfillskip}{0pt}
\noindent
Natural language has become a common interface between people and foundation models, allowing users to set goals, specify constraints, and correct a model's behavior as a task unfolds. As multimodal foundation models become increasingly capable of understanding physical environments and planning complex tasks, we investigate whether we can build a universal action interface between agents and the physical world. While existing robot policies can perform a wide range of manipulation tasks, they often struggle to follow fine-grained instructions about how to perform them and require extensive fine-tuning to generalize to new embodiments.
In this report, we present \textbf{Versal}, a generalist manipulation model that achieves fine-grained language steerability and cross-embodiment generalization. The central idea is to make behavioral distinctions explicit in language while aligning manipulation skills across embodiments in a unified action space. To this end, we develop a hierarchical annotation pipeline that captures both task-level goals and fine-grained execution details of atomic actions, together with a unified action space that represents fingertip motion in calibrated head and wrist camera frames. We pre-train Versal exclusively on $\sim$21,000 hours of demonstrations retained after cleaning and filtering public robot datasets.
With a single pre-trained model and no post-training, Versal can directly control previously unseen robots, allowing users to simultaneously specify arm selection, motion constraints, and approach direction through a single natural language instruction.
In experiments, we find that task success alone can mask substantial differences in how faithfully manipulation policies follow fine-grained instructions. To capture these differences, we build a diagnostic benchmark that disentangles trajectory-level instruction following from task completion and evaluates generalization across embodiments. On novel instructions, Versal substantially outperforms existing open-source and API-based manipulation models on both measures across all three robots evaluated, without any post-training. We also find that Versal can refine precision manipulation skills with a small number of targeted human corrections. For long-horizon manipulation, we pair Versal with Astra, a high-level agentic system that monitors the scene and plans ahead while Versal handles high-frequency control. Astra can revise instructions mid-execution or briefly take over to correct errors. On RoboDojo, this asynchronous collaboration increases the episode completion rate and reduces execution time relative to Astra alone. Beyond improving immediate task performance, Astra's interventions provide corrective demonstrations from which Versal can learn, offering a path toward continual self-improvement and accelerating the acquisition of specialized skills that initially require agent intervention.
\par
}
\end{lvabstract}

\begin{figure}[!ht]
\centering
\vspace{-6pt}
\includegraphics[width=0.88\linewidth]{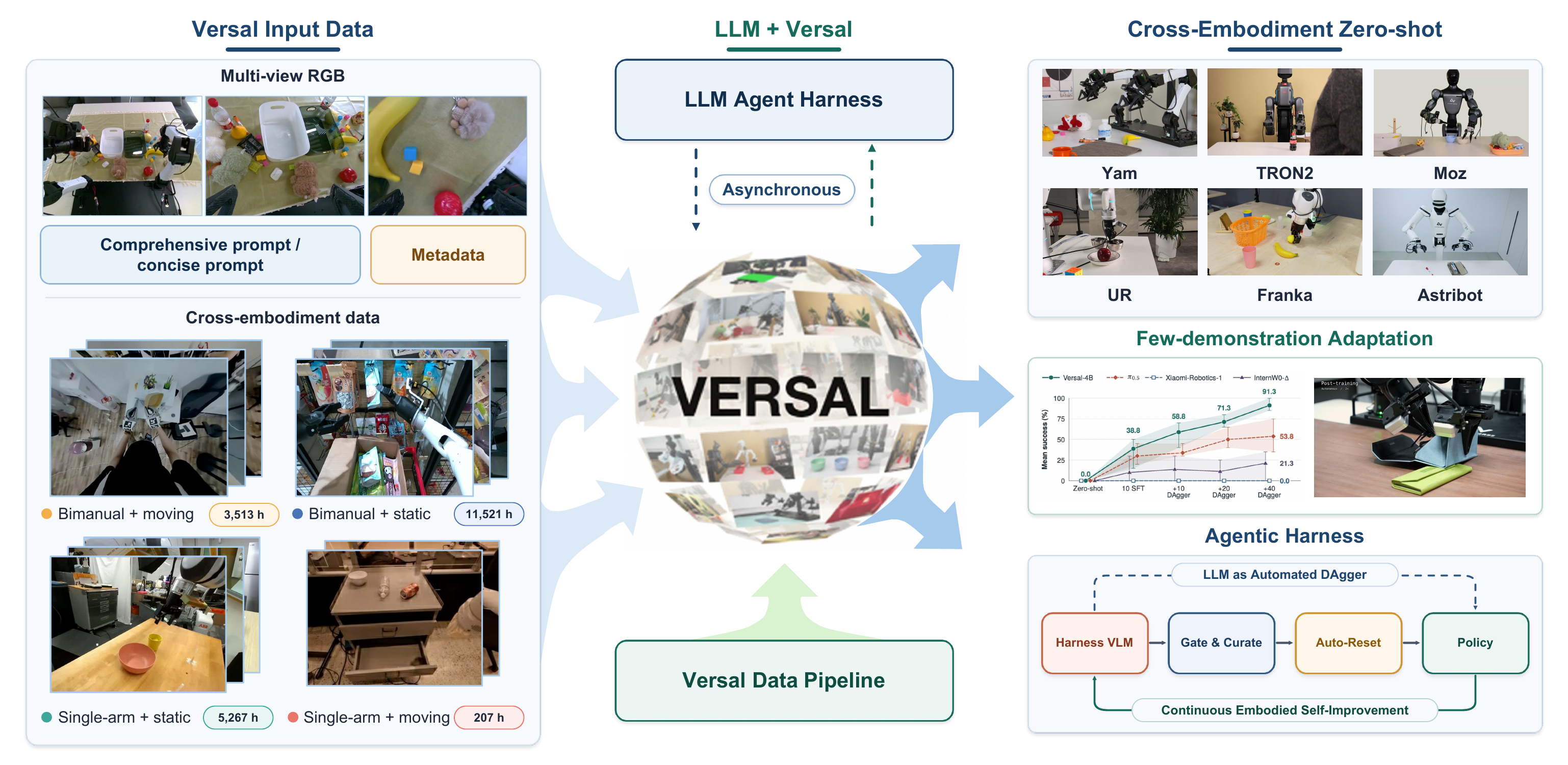}
\vspace{-4pt}
\caption{\textbf{Versal methodology and system overview.} Left: input sufficiency (multi-view RGB, explicit head/wrist calibration, mixed fine/coarse atomic language with idle/habit pruning) and training from cross-embodiement open-source data. Middle: A highly adaptable LLM-agentic model Versal((Versal-16B uses the UAM framework~\citep{uam2026} with BAGEL-initialized VLM and Generation Experts, while Versal-4B and Versal-9B are initialized from Qwen3.5-VL.). Right: Versal demonstrates strong cross-embodiment transfer and few-shot adaptation capabilities. It also supports asynchronous dual-system deployment in agentic applications and shows potential for embodied self-evolution.}\label{fig:vf01}
\end{figure}

\clearpage
\input{sections/01_intro}
\input{sections/02_method}

\input{sections/03_experiments}
{\setlength{\parskip}{2pt}\linespread{1.01}\selectfont\input{sections/04_related}
\input{sections/05_conclusion}
\input{sections/06_contributors}

\bibliographystyle{unsrtnat}
\setlength{\bibsep}{0.8pt}
\vspace{-4pt}\bibliography{references}}

\clearpage
\appendix
\input{sections/A}
\input{sections/B_uam_arch}
\input{sections/C}
\input{sections/dojoscope_appendix}

\end{document}

%% file: sections/01_intro.tex
\section{Introduction}
\label{sec:intro}
Natural language has become a common interface between people and foundation models, allowing users to set goals, specify constraints, and correct a model's behavior as a task unfolds. 
As multimodal foundation models become increasingly capable of understanding physical environments and planning complex tasks, we investigate whether we can build a universal interface between agents and the physical world. Recent advances in robotic manipulation have progressively demonstrated this potential, from language models that invoke predefined robot skills~\cite{saycan2022}, to multimodal generalist policies that directly generate continuous actions~\cite{pi0_2024,pi05_2025}.

Despite substantial progress on standard manipulation benchmarks~\cite{libero2023,qwenrobotmanip2026}, existing robot policies still fall short of a universal action interface. Many pre-trained policies require extensive fine-tuning for specific downstream tasks, environments, or embodiments, limiting their out-of-the-box usability for human users and AI agents. A truly universal action interface should allow users and agents to elicit new behaviors through natural language alone and carry the same instructions across robots without repeatedly adapting the underlying policy. We argue that pre-training itself should yield a policy that can be deployed directly across diverse embodiments while faithfully following fine-grained instructions, leaving post-training primarily for the acquisition and refinement of specialized skills.

A central challenge in pre-training a universal action interface is that existing robot datasets often obscure behavioral differences that a policy should distinguish while introducing representational differences between skills that could otherwise be shared. For example, the same instruction, \emph{pick up the mug}, may describe entirely different grasps, whereas executing the same grasp on different robots may require substantially different joint trajectories. We build \textbf{Versal}, a generalist manipulation model that addresses both mismatches through \emph{grounded pre-training} on over 21,000 hours of post-cleaning, post-filtering demonstrations drawn exclusively from public robot datasets (reporting only the final hours retained after cleaning and screening, without counting raw pre-cleaning data). To make behavioral differences explicit in language, we segment demonstrations into atomic actions, remove prolonged pauses and incidental motions, and use multimodal models to generate descriptions ranging from concise task goals to detailed instructions specifying which arm to use, where to make contact, and how quickly to move. To facilitate skill transfer across embodiments, we define a \emph{unified action space} that represents the motion of a shared fingertip tool center point (TCP) in the calibrated coordinate frames of both the head and wrist cameras. This formulation enables a single Versal checkpoint to be deployed directly across robots with different kinematics and camera configurations without any post-training.

With a single pre-trained checkpoint, Versal can perform a diverse range of manipulation tasks across unseen robots without any post-training. Beyond specifying task goals, users can steer how Versal executes individual actions through natural language. For instance, users can simultaneously specify arm selection, motion constraints, and approach direction through a single instruction such as \emph{keep the right arm still and move the left gripper from left to right to grasp the mug}. To systematically characterize these capabilities, we introduce \textbf{VersalScope}, a diagnostic benchmark comprising 360 atomic subtasks across 42 scene families that disentangles instruction following from task completion and evaluates transfer across embodiments. We further find that the manipulation skills acquired during pre-training provide a promising foundation for data-efficient post-training. On YAM, we adapt Versal to four precision manipulation tasks, including peg insertion, earplug packing, bottle opening, and fragile chip transfer, using just ten demonstrations per task and 1,000 optimization steps per policy. These demonstrations amount to an estimated 2.7--8.2 minutes of active manipulation per task. Additional corrective demonstrations collected during execution allow us to further refine these skills by targeting the specific contact and alignment errors encountered by the policy.

Versal’s fine-grained language steerability and cross-embodiment generalization make it particularly well suited to agentic manipulation. An agent can delegate the high-frequency control required for precise, contact-rich manipulation to Versal while retaining the flexibility to guide and intervene in the execution process. We instantiate this collaboration through an asynchronous dual system, in which Astra continuously reasons about the evolving scene while Versal executes the current instruction. For example, when stacking objects in a prescribed order, Astra can identify the next object to pick up as Versal places the current one. If the stack shifts, Astra can revise the placement instruction or briefly take over through the calibrated Fixed-TCP interface to correct a misalignment. Beyond their immediate role in task execution, these interventions provide valuable demonstrations of how to recover from errors that arise during autonomous operation. Combined with Versal’s capacity for data-efficient post-training, such demonstrations offer a natural path toward continuous self-improvement, allowing Versal to gradually acquire skills that initially require agent intervention.

Our contributions are as follows.

\textbf{A generalist action interface for humans and AI agents.}
We introduce \textbf{Versal}, a generalist manipulation model that enables humans and AI agents to control previously unseen robots through natural language, without any specific fine-tuning. 
Beyond task-level instructions, it supports fine-grained control over individual actions by specifying arm selection, approach direction, and which action mode to employ, all in one instruction.
Versal further supports asynchronous collaboration with agents by responding to updated instructions mid-execution, allowing agents to redirect ongoing actions as the scene evolves.

\textbf{A unified pre-training framework for steerable cross-embodiment control.}
We address two complementary representational mismatches in robot demonstrations. 
To make behavioral distinctions explicit, we develop a hierarchical annotation pipeline that captures task goals and fine-grained execution details of atomic actions.
To align manipulation skills across embodiments, we introduce a unified action space that represents the motion of a shared fingertip TCP in calibrated head and wrist camera frames, abstracting away robot-specific kinematic differences.
Under this framework, we pre-train Versal on 21,000 hours of demonstrations from public datasets, achieving fine-grained steerability with cross-embodiment generalization.

\textbf{A new standard for evaluating instruction following across robots.}
We introduce \textbf{VersalScope}, a diagnostic benchmark comprising 360 atomic subtasks across 42 scene families that disentangles trajectory-level instruction following from task completion.
We argue that success on familiar instructions is an insufficient proxy for the generality of an action interface and its test lies in following novel, fine-grained instructions across diverse embodiments.
Without any post-training, Versal substantially outperforms existing open-source and API manipulation models on both instruction following and task success across all three robots.

\textbf{Data-efficient skill acquisition and refinement.}
We demonstrate that Versal can acquire specialized manipulation skills from just ten demonstrations and further refine them through targeted corrective interventions.
Across four precision manipulation tasks, Versal raises the mean success rate from 38.8\% to 91.3\% with 40 additional corrections per task, averaging less than 15 minutes of active manipulation data and requiring only 1,000 optimization steps per policy.

%% file: sections/02_method.tex
\section{Versal: Grounded Pretraining for Deployable Generalist Control}
\label{sec:method}

\subsection{Methodology}
\label{sec:method-overview}
Whereas pretrained large language and generative models are directly usable zero-shot and rely on post-training primarily for targeted refinement, most pretrained robot policies act only as implicit initializations that require heavy scene-, task-, and embodiment-specific fine-tuning~\citep{pi0_2024,groot2025}. \textbf{Versal} closes this gap by shifting robotic pretraining toward a \emph{directly deployable single checkpoint} trained exclusively on open-source data and capable of zero-shot, multi-task execution across heterogeneous embodiments and viewpoints (Figure~\ref{fig:vf01}).

\begin{figure}[!ht]
\centering
\includegraphics[width=\linewidth]{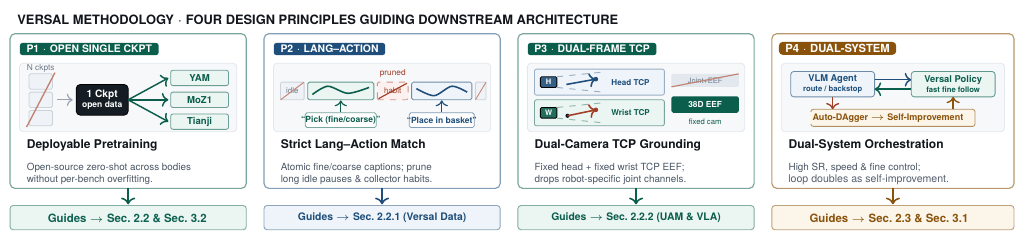}
\caption{\textbf{Versal's four methodological principles and downstream design map.} Each principle translates a first-principles diagnosis of pretraining misalignment into concrete architectural choices across the Versal Data Pipeline (Sec.~\ref{sec:method-data}), Versal-16B (UAM framework) and Versal-4B/9B Qwen3.5-VL variants (Sec.~\ref{sec:method-model}), agentic asynchronous dual-system orchestration (Sec.~\ref{sec:method-agentic}), and diagnostic simulation (Sec.~\ref{sec:sim-bench}).}\label{fig:vf-principles}
\end{figure}

Diagnosing why prior checkpoints cannot be deployed directly reveals structural mismatches across inputs, supervision targets, and system orchestration. Versal is governed by four concise principles (Figure~\ref{fig:vf-principles}):
\begin{itemize}
  \item \textbf{P1 --- Directly deployable open-source pretraining.} Pretraining itself must transfer across bodies and views in a single checkpoint trained exclusively on publicly available open-source corpora (without proprietary post-training data), leaving post-training for specialized precision or residual dynamics gaps (e.g., PD gains $K_p/K_d$) rather than overfitting to one benchmark.
  \item \textbf{P2 --- Input sufficiency and strict language--action correspondence.} A compact policy ($\le 20\text{B}$) requires complete geometric conditioning (camera intrinsics and extrinsics) and unambiguous, non-reasoning language specifying viewpoint changes, target objects, motion modes (arm, approach side, contact region, hold/home), and object state transitions. Conversely, motions that cannot be faithfully described in language---such as unreasonably long stationary pauses and teleoperator collection-habit artifacts---must be pruned (Section~\ref{sec:method-data}).
  \item \textbf{P3 --- Output learnability via dual-camera fixed-frame TCP grounding.} Supplying calibration inputs alone cannot make embodiment-specific joint angles learnable across unseen hardware under finite data scale. In contrast to prior joint-plus-EEF formulations, and building on camera-centric pretraining~\citep{ucagp2026,egox2026}, Versal removes joint channels altogether and supervises two canonical, visually grounded targets simultaneously: \emph{fixed head-camera-frame TCP EEF} (invariant global reaching) and \emph{fixed wrist-camera-frame TCP EEF} (how the contact point moves and rotates as seen from the frozen chunk-start wrist camera, resolving severe cross-body wrist-mount variance; Section~\ref{sec:method-model}).
  \item \textbf{P4 --- Agentic orchestration for high-success fine execution and self-improvement.} Orchestrating a strongly language-following policy with an asynchronous VLM agent achieves three goals simultaneously: \emph{high success rate}, \emph{high execution efficiency}, and \emph{fine manipulation}---the high-frequency policy executes smooth contact-rich motion efficiently while the VLM provides semantic routing, visual backstop, and calibrated precision adjustments whenever the policy struggles. Executing this collaborative loop also functions as an \emph{automated DAgger}~\citep{dagger2011} process: agent-patched recoveries and automatic resets continuously collect on-policy improvement data, closing the loop toward continuous \emph{self-improvement} for embodied foundation models (Section~\ref{sec:method-agentic}) and motivating a dedicated diagnostic benchmark (Section~\ref{sec:sim-bench}).
\end{itemize}

\FloatBarrier
\subsection{Versal Data Pipeline and model architecture}
\label{sec:method-core}

\subsubsection{Versal Data Pipeline: open-source curation, geometric grounding, and atomic language annotation}
\label{sec:method-data}
Our training corpus relies \textbf{exclusively on publicly available open-source robot datasets}, without collecting or using proprietary in-house post-training data, enabling open-source release of all resulting models. Because heterogeneous public datasets diverge across temporal lag, camera placement, lens distortion, kinematic base frames, end-effector origins, rotation sign conventions, control frequencies, and caption quality, our four-stage Versal Data Pipeline (Figure~\ref{fig:vf02}; full specification and dataset catalog in Appendix~\ref{app:protocol}) automates $>95\%$ of ingestion, calibration, atomic curation, and velocity alignment while retaining lightweight human confirmation at critical geometric checkpoints.

\begin{figure}[!ht]
\centering
\includegraphics[width=0.97\linewidth]{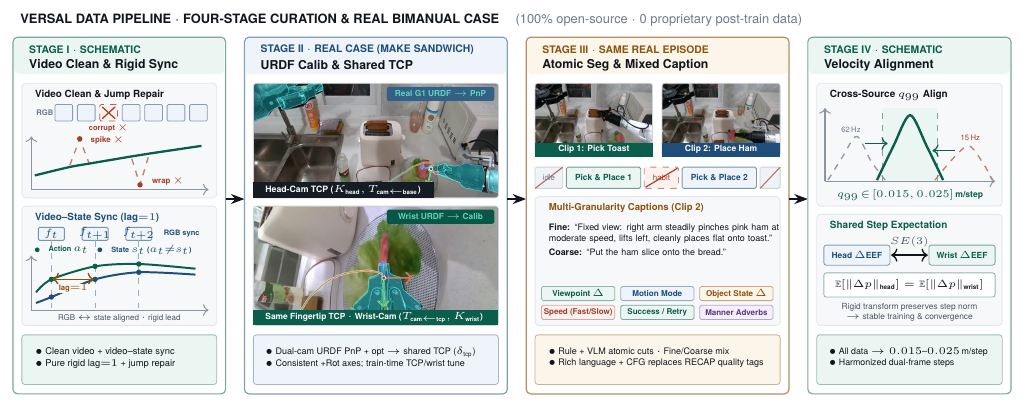}
\caption{\textbf{Four-stage Versal Data Pipeline illustrated with action schematics and a real bimanual episode case.} Stage~I (schematic): video cleaning, video--state temporal alignment, rigid-kinematics alignment ($\text{lag}{=}1$, distinct state/action curves), and jump repair. Stage~II (real bimanual sandwich-making episode): URDF link projection for temporal PnP calibration and human-confirmed shared fingertip TCP + consistent rotation axes projected simultaneously onto both head and wrist views with future 3D TCP trajectories. Stage~III (same episode): hybrid atomic segmentation with idle/habit pruning and mixed fine/coarse captions encoding viewpoint changes, motion modes, state transitions, speed, outcome, and manner adverbs (a general language alternative to scalar quality tags). Stage~IV (schematic): cross-source velocity alignment across all datasets to $q_{99}\!\in\![0.015, 0.025]$\,m/step, harmonizing the identical step-size expectation shared by head- and wrist-camera relative EEF.}\label{fig:vf02}
\end{figure}

\paragraph{Stage I: Video cleaning, video--state synchronization, and rigid-kinematics alignment.}
Raw open-source demonstrations are ingested read-only, beginning with automated video cleaning (filtering corrupted, frozen, blank, or dropped camera frames) and video--state temporal synchronization across multi-camera RGB streams, proprioceptive states, and commanded actions. We standardize all pretraining corpora into purely rigid-kinematics trajectories with a uniform 1-step state--action temporal lag ($\text{lag}{=}1$): the action $a_t$ targets the immediate next physical transition while state $s_t$ and action $a_t$ remain physically distinct (preserving actuation lead rather than duplicating static states or suffering variable multi-frame controller lag across datasets). Automated signal filters further repair or remove extreme kinematic jumps, rotation sign-flip/wrap discontinuities, tracking dropouts, and frame--action desynchronization anomalies before geometric calibration.

\paragraph{Stage II: Dual-camera calibration, shared fingertip TCP confirmation, and unified EEF alignment.}
To recover accurate intrinsics and extrinsics for \emph{both} primary head cameras ($K_{\text{head}}, T_{\text{cam}\leftarrow\text{base}}$) and wrist-mounted cameras ($K_{\text{wrist}}, T_{\text{camera}\leftarrow\text{eef}}$) across uncalibrated public corpora, we adopt a two-step offline geometric pipeline inspired by CalibAll~\citep{caliball2025}: we first project each robot's URDF kinematic mesh into the observed RGB frames to initialize camera poses via temporal Perspective-n-Point (PnP), and then refine both intrinsic and extrinsic parameters through iterative multi-basin reprojection and mask optimization (masking out cables, wires, and held objects). Following camera calibration, human visual inspection confirms the physical Tool Center Point (TCP) offset $\delta_{\text{tcp}}$ on every active source so that \emph{both} the head-camera frame and the wrist-camera frame anchor to the exact same physical gripper fingertip contact point rather than divergent mechanical flanges, while strictly enforcing consistent right-handed positive rotation directions across all datasets ($E_0{=}1$\,mm / $0.1^\circ$ coordinate parity):
\begin{equation}
  p_{\text{cam},t} = T_{\text{cam}\leftarrow\text{base},t}\,p_{\text{base},t}, \qquad
  p_{\text{tcp},t} = p_{\text{eef},t} + R_{\text{eef},t}\,\delta_{\text{tcp}}.
  \label{eq:cam-tcp}
\end{equation}
Furthermore, rather than baking immutable offsets into petabyte-scale archives, our pipeline applies training-time geometric fine-tuning---adjusting both the local TCP offset and wrist-camera extrinsic transforms on-the-fly during data loading,
\begin{equation}
  T_{\text{used}} = T_{\text{stored}} \cdot \mathrm{Translation}(\delta_{\text{tcp}}),
  \label{eq:wrist-calib}
\end{equation}
verified for $SO(3)$ orthogonality and unit determinant ($\le 10^{-4}$). Every trajectory is then expressed uniformly in both canonical camera-centric targets---fixed head-camera-frame TCP EEF and frozen chunk-start wrist-camera-frame TCP EEF---while physical outliers are filtered out. Whenever the primary head camera moves (e.g., mobile bases, active head mounts, or handheld egocentric rigs), the entire future action chunk is transformed into the fixed primary camera coordinate frame frozen at chunk frame~0 ($T_{\text{cam}_0\leftarrow\text{base}}$), ensuring that all end-effector displacements induced by camera or mobile-base motion are faithfully captured within the current chunk-start camera frame.

\paragraph{Stage III: Hybrid atomic segmentation, multi-granularity captioning, and language-based quality conditioning.}
Long-horizon episodes are cut into atomic \emph{pick} or \emph{pick-and-place} clips via hybrid action-tag rules and pure-VLM boundary detection, then annotated by frontier proprietary multimodal models for viewpoint changes, object motion and mode (active arm, approach side, contact region), object state transitions, movement speed (fast/slow), execution outcome (success/retry), and manner adverbs (e.g., \emph{steadily}, \emph{gently}). Un-describable segments---long idle pauses and teleoperator collection-habit artifacts---are pruned (Principle~P2). Under API budget constraints, we train on mixed fine- and coarse-grained captions, which simultaneously improves robustness to concise or unformatted human instructions (Section~\ref{sec:exp-atomic}). Rich captions encoding speed, outcome, and manner adverbs generalize scalar quality tags such as RECAP~\citep{recap2025} into natural language; paired with random language masking and Classifier-Free Guidance (CFG; Section~\ref{sec:method-model}), they directly condition both instruction adherence and execution quality (Section~\ref{sec:exp-atomic}).

\paragraph{Stage IV: Idle trimming and cross-source velocity normalization.}
Residual leading and trailing stationary margins are trimmed so action onset and termination align cleanly with atomic caption boundaries. To reconcile heterogeneous native recording rates (15--62\,Hz) and execution speeds across open-source corpora without distorting physical dynamics, we measure within-episode adjacent TCP $L_2$ 99th-percentile ($q_{99}$) displacement and apply integer or fractional temporal resampling so that all datasets align uniformly to the $0.015\text{--}0.025$\,m/step interval ($q_{99}\!\in\![0.015, 0.025]$\,m/step), paired with shared percentile normalization statistics ($q_{01}$--$q_{99}$) across training and deployment. Because wrist-camera relative EEF and head-camera relative EEF differ \emph{only by a rigid coordinate-frame transformation} (an $SE(3)$ change of basis preserving Euclidean step magnitude), both representations share the same expected step size; aligning step velocity across heterogeneous datasets therefore harmonizes both dual-frame action targets simultaneously and stabilizes policy training and convergence.

\vspace{2pt}
\noindent\begin{minipage}[t]{0.47\linewidth}
\vspace{0pt}
\noindent\textbf{Open-source corpus distribution and weighting.}\par\smallskip
Our 100\% open-source action corpus totals \textbf{21,446\,h} of retained demonstrations after automated quality filtering, calibration screening, idle/habit pruning, and multimodal re-captioning (raw pre-cleaning hours are not counted in this total), spanning bimanual and single-arm morphologies, static and moving primary viewpoints, and wrist-equipped as well as head-only camera setups (Figure~\ref{fig:vf-corpus}).

\smallskip
Rather than sampling strictly in proportion to raw or square-root hours ($\sqrt{H}$), we apply quality-aware sampling weights across sources: datasets with lower annotation fidelity or weaker task quality receive substantially lower sampling weights than $\sqrt{H}$ scaling. Full post-cleaning hours, sampling weights, and citations are detailed in Appendix~\ref{app:protocol} (Tables~\ref{tab:data-inventory}--\ref{tab:alignment-plan}).
\end{minipage}\hfill
\begin{minipage}[t]{0.50\linewidth}
\vspace{0pt}
\centering
\includegraphics[width=\linewidth]{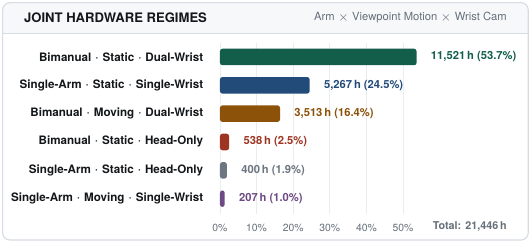}
\captionof{figure}{\textbf{Open-source corpus distribution by joint hardware regime (21,446\,h post-cleaning).} Retained hours remaining after all cleaning and filtering stages (excluding raw pre-cleaning volume) across six hardware regimes defined by arm morphology (\emph{Bimanual} vs.\ \emph{Single-Arm}), primary viewpoint motion (\emph{Static} fixed camera vs.\ \emph{Moving} mobile-base, active-head, or handheld UMI camera), and wrist sensing (\emph{Dual-Wrist}, \emph{Single-Wrist}, or \emph{Head-Only}). Complete source catalog, sampling weights, and citations appear in Appendix~\ref{app:protocol} (Table~\ref{tab:data-inventory}).}\label{fig:vf-corpus}
\end{minipage}
\vspace{2pt}

\FloatBarrier
\subsubsection{Model architecture, I/O, training, and inference optimization}
\label{sec:method-model}

\begin{figure}[!ht]
\centering
\includegraphics[width=0.80\linewidth]{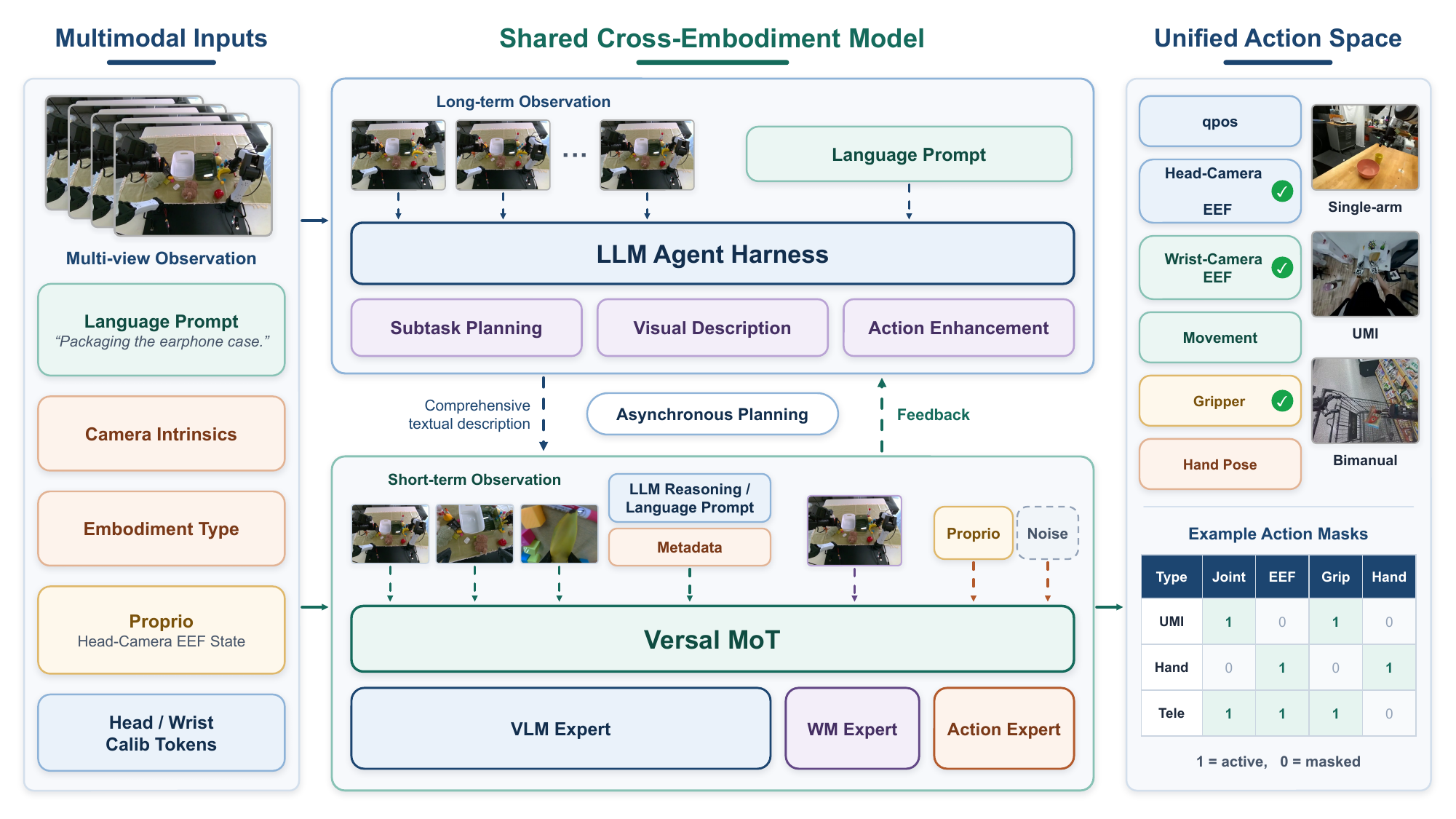}
\caption{\textbf{Versal architecture (UAM framework~\citep{uam2026}), Qwen3.5-VL variants, inputs/outputs, and optimized serving.} Left: unified inputs combining multi-view current RGB, a single-frame subtask-start history image, mixed fine/coarse bilingual instructions, explicit head/wrist camera calibration tokens ($K_{\text{head}}$, $T_{\text{camera}\leftarrow\text{tcp}}$, $K_{\text{wrist}}$), and 20D proprioception. Center: Versal-16B adopting the UAM framework~\citep{uam2026} (VLM and Generation/Dorsal Experts initialized from BAGEL~\citep{bagel2025}, paired with a dense AdaLN flow-matching Action Expert; full attention mask and single-pass Gen Expert in Appendix~\ref{app:uam-arch}), alongside two lightweight Qwen3.5-VL variants (Versal-4B and Versal-9B). Right: compact 38D dual-camera fixed-frame TCP EEF output, Classifier-Free Guidance (CFG).}\label{fig:vf03}
\end{figure}

\paragraph{Architecture: UAM framework and Qwen3.5-VL variants.}
Our Versal-16B model adopts the dual-stream Unified Action Model (UAM) architecture and training framework~\citep{uam2026} (Figure~\ref{fig:vf03}), which couples three parallel Mixture-of-Transformers (MoT) experts through shared self-attention: a semantic VLM (Understanding) Expert ($E_{\text{sem}}$), a parallel Generation / Dorsal Expert ($E_{\text{dor}}$) supervised by visual-dynamics prediction to absorb control-relevant spatiotemporal features without eroding pretrained VLM semantics (the \emph{embodiment tax}), and a dense Adaptive Layer Normalization (AdaLN) flow-matching~\citep{flowmatching2023} Action Expert ($E_{\text{act}}$)~\citep{act2023,pi0_2024}. Within this UAM architecture, BAGEL~\citep{bagel2025} initializes both $E_{\text{sem}}$ and $E_{\text{dor}}$ (paired with a frozen FLUX~VAE encoder). Complete block-wise MoT attention masks and the single-pass $E_{\text{dor}}$ training/inference mechanism---which executes $E_{\text{dor}}$ strictly once at test time without iterative image denoising---are detailed in Appendix~\ref{app:uam-arch}. Because visual-dynamics generation adds training overhead, we also release two training-efficient Qwen3.5-VL variants for convenient community use: Versal-4B and Versal-9B (32-layer hybrid 24 Gated DeltaNet + 8 Full Attention backbones paired with a 32-layer AdaLN Action Expert, $d_{\text{act}}{=}1024$, FFN width $4096$, omitting $E_{\text{dor}}$), sharing the exact same data pipeline, input/output contract, and serving stack.

\paragraph{Model inputs and outputs.}
Directly instantiating Principles~P2 and~P3, Versal-16B, Versal-9B, and Versal-4B share a unified, geometry-grounded I/O interface:
\begin{itemize}
  \item \textbf{Inputs (Principle~P2):} \emph{(i)}~three ordered current-step RGB views (primary head view plus optional right/left wrist views with forced-dropout positional placeholders); \emph{(ii)}~a single-frame initial (subtask-start) history image (routed as a clean $t{=}0$ VAE latent into $E_{\text{dor}}$ in Versal-16B, or as an initial visual block in Versal-4B/9B), serving a dual purpose---it supplies compact visual \emph{history} anchoring execution progress from subtask onset without multi-frame overhead, and provides an explicit start-state visual anchor tightly aligned with the input language instruction so $E_{\text{dor}}$ can cleanly learn start-to-end visual transitions; \emph{(iii)}~mixed fine/coarse atomic language instructions (with 10\% random language masking); \emph{(iv)}~explicit camera geometry tokens comprising 4D normalized head intrinsics $[f_x/W, f_y/H, 2c_x/W{-}1, 2c_y/H{-}1]$ plus live 9D wrist extrinsics ($T_{\text{camera}\leftarrow\text{tcp}}$ as 3D translation + 6D rotation) and 4D normalized wrist intrinsics ($K_{\text{wrist}}$); and \emph{(v)}~compact 20D fixed head-camera TCP proprioception and dual grippers.
  \item \textbf{Outputs (Principle~P3):} Removing robot-specific joint channels altogether, the Action Expert predicts a compact \textbf{38D dual-camera fixed-frame TCP EEF} chunk ($H{=}50$): fixed wrist-camera-frame TCP translation, 6D rotation delta, and clipped gripper openness $[0,1]$ for right/left arms (dims 0--19, expressed in the frozen chunk-start wrist-camera frame) alongside fixed head-camera-frame TCP deltas (dims 20--37). At inference, 10-step Euler integration paired with Classifier-Free Guidance (CFG) over the 10\% masked-language branch amplifies both instruction adherence and execution-quality steering over Stage~III's descriptive speed, outcome, and manner captions.
\end{itemize}

\paragraph{Model training and preprocessing.}
The UAM-based Versal-16B and Qwen3.5-VL variants follow complementary training schedules over the same curated corpus and action-chunk formulation. Versal-16B (UAM) undergoes a two-stage training curriculum: first, a world-model pretraining stage optimizes $E_{\text{sem}}$ and $E_{\text{dor}}$ exclusively on subtask-start-to-subtask-end visual-dynamics flow matching without action supervision, grounding spatiotemporal scene transitions before policy learning; second, joint visuomotor pretraining attaches $E_{\text{act}}$ and co-trains action-chunk prediction alongside single-pass subtask-end visual-dynamics flow matching (Appendix~\ref{app:uam-arch}). By contrast, Versal-4B and Versal-9B bypass world-model pretraining and $E_{\text{dor}}$, attaching an initialized AdaLN Action Expert directly to the pretrained Qwen3.5-VL backbone for direct end-to-end visuomotor training. Across all three variants, $E_{\text{act}}$ predicts $H{=}50$-step action chunks supervised by continuous-time flow-matching velocity MSE under $\mathrm{Beta}(1.5,1)$ timestep sampling (masking padded tail steps) with 10\% random language dropout for CFG. For preprocessing, all multi-view RGB images use aspect-ratio-preserving dynamic resolution bounded by a fixed per-image pixel budget and aligned to vision-encoder patch strides, avoiding fixed-square warping that introduces geometric distortion and semantic drift (such as stretching circular objects into ellipses). Proprioceptive states, camera calibration tokens, and metadata are fed directly without statistical normalization to preserve exact physical meaning across sensors. For the learned action targets, because Stages~I--IV uniformly align coordinate frames, shared fingertip TCPs, and step velocities across every dataset and robot, we compute only two global cross-dataset percentile normalizers ($q_{01}$--$q_{99}$)---one shared across all head-camera EEF targets and one shared across all wrist-camera EEF targets (with grippers clipped directly to $[0,1]$)---eliminating per-dataset or per-embodiment normalization statistics and enabling direct zero-shot deployment across unseen embodiments.

\paragraph{Inference optimization.}
We cache the observation prefix across ten Euler steps and replay CUDA graphs to reduce dispatch overhead. Batching the two classifier-free guidance (CFG) branches cuts Action Expert calls from 20 to 10 per guided chunk. We then tune matrix multiplications for the fixed action shape in Versal-4B and 9B and batch compatible prefix projections in Versal-16B (Appendix~\ref{app:infer-opt}). At CFG scale four, these optimizations accelerate sampling by $13.49\times$--$30.40\times$ over native inference (Table~\ref{tab:infer-latency}).

\input{tables/inference_latency}

\FloatBarrier
\subsection{Agentic asynchronous dual-system orchestration}
\label{sec:method-agentic}
\begin{figure}[!ht]
\centering
\includegraphics[width=\linewidth]{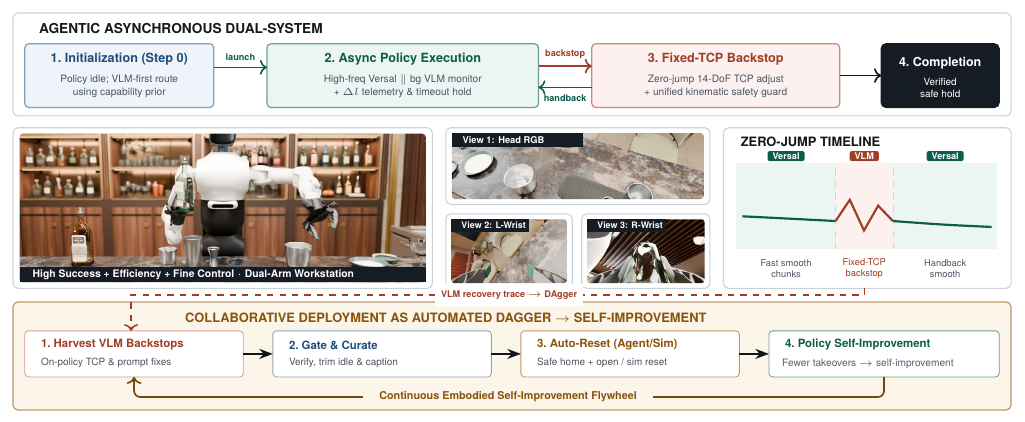}
\caption{\textbf{Agentic asynchronous dual-system orchestration and potential embodied self-evolution.} Top: persistent agentic four-state orchestrator (Initialization $\to$ Async Policy $\parallel$ Monitor $\leftrightarrow$ Calibrated Fixed-TCP Backstop $\to$ Verified Completion) driven by five structured control actions with zero hard-coded takeover heuristics. Middle: three-view full-resolution RGB input (head + dual wrist) and dual-arm workstation timeline showing high-frequency Versal execution bridged by surgical Fixed-TCP backstop segments. Bottom: potential extension harvesting agentic recoveries via automated DAgger + reset toward embodied self-evolution.}\label{fig:vf04}
\end{figure}

To simultaneously achieve high task success rate, high execution efficiency, and fine manipulation capability---without forcing brittle long-horizon reasoning or memory into the low-level policy---we embed Versal inside an agentic asynchronous dual-system architecture (Figure~\ref{fig:vf04}), where the upper-level orchestrator can be instantiated with powerful frontier VLMs such as GPT-6 Astra.

\paragraph{Agentic four-state orchestrator and control contract.}
A persistent multi-turn VLM agent (e.g., GPT-6 Astra, reusing conversation context for low hot-turn latency) observes three full-resolution RGB streams (head and dual wrist) plus calibrated TCP telemetry, governing runtime orchestration through five structured actions without hard-coded takeover heuristics:
\begin{enumerate}
  \item \textbf{Agentic initialization (Step 0):} With the policy idle at episode start, the agent grounds the live three-view scene against Versal's capability prior and either launches asynchronous policy execution with a concrete atomic prompt, or enters direct precision control for delicate/out-of-distribution steps.
  \item \textbf{Asynchronous dual-thread execution:} Versal streams high-frequency action chunks on the main thread while the agent monitors live views and TCP displacement ($\Delta l_{\text{prev}}, \Delta l_{\text{start}}$) in the background, applying lock-safe chunk-boundary updates: \emph{continue}, \emph{re-prompt} (advancing to the next atomic instruction while clearing stale visual history), \emph{precision takeover}, or \emph{terminate}. Bounded timeout and unconfirmed-step caps trigger a safe hold under network latency.
  \item \textbf{Calibrated Fixed-TCP precision backstop:} Upon stall, drift, or sub-centimeter alignment needs, the agent commands calibrated 14-DoF Fixed-TCP poses (closed-fingertip world $(x,y,z)$ plus fingertip-pivoting start-relative rotations) via zero-jump handover from the live pose under workspace, table-floor, speed, and anti-collision safety guards, returning lag-aware arrival feedback before handing routine subtasks back to Versal or terminating.
\end{enumerate}

Beyond immediate deployment performance, this agentic collaborative loop also opens a natural path toward embodied self-improvement as a future extension: whenever Versal hesitates or fails, the agent's prompt steering and Fixed-TCP backstop complete the exact failure segment on-policy, acting as an automated DAgger~\citep{dagger2011} mechanism that, paired with automatic resets and Stage~III curation, can continuously harvest recovery trajectories to expand standalone policy coverage and progressively reduce agentic interventions over time.

%% file: tables/inference_latency.tex
\begin{table}[!ht]
\centering
\caption{\textbf{Cumulative inference optimizations on an NVIDIA RTX PRO 6000.} Each row adds to the preceding stage. We report median latency (chunk rate in parentheses) over 20 matched trials after two warm-ups. Speedups are relative to native sampling at CFG 1 and 4, respectively. Timing includes image processing, ten Euler steps with a BF16 backbone, and FP32 transfer of the 50-action chunk to the host.}
\label{tab:infer-latency}
\lvtabstyle\sz{8.15}{10.5}
\setlength{\tabcolsep}{2.5pt}
\renewcommand{\arraystretch}{1.07}
\begin{tabular*}{\linewidth}{@{\extracolsep{\fill}}llrrr@{}}
\lvtoprule
\rowcolor{shade}\textbf{Model} & \textbf{Optimization Stage} & \textbf{No CFG (ms / Hz)} & \textbf{With CFG (ms / Hz)} & \textbf{Speedup} \\
\lvmidrule
\textbf{Versal-4B} & Native eager sampling & 1,140.50 (0.88) & 2,250.14 (0.44) & 1.00$\times$ \\
& + Packed views and CUDA graphs & 85.25 (11.73) & 147.11 (6.80) & 13.38$\times$ / 15.30$\times$ \\
 & + Fused kernels and batched CFG & 65.06 (15.37) & 83.75 (11.94) & 17.53$\times$ / 26.87$\times$ \\
 & + Tuned GEMMs and stream overlap & \textbf{58.13 (17.20)} & \textbf{74.02 (13.51)} & \textbf{19.62$\times$ / 30.40$\times$} \\
\lvrowrule
\textbf{Versal-9B} & Native eager sampling & 1,113.75 (0.90) & 2,224.43 (0.45) & 1.00$\times$ \\
& + Packed views and CUDA graphs & 94.52 (10.58) & 159.68 (6.26) & 11.78$\times$ / 13.93$\times$ \\
 & + Fused kernels and batched CFG & 75.80 (13.19) & 96.63 (10.35) & 14.69$\times$ / 23.02$\times$ \\
 & + Tuned GEMMs and stream overlap & \textbf{68.90 (14.51)} & \textbf{89.21 (11.21)} & \textbf{16.17$\times$ / 24.93$\times$} \\
\lvrowrule
\textbf{Versal-16B} & Native eager sampling (CPU VAE) & 2,003.65 (0.50) & 3,821.87 (0.26) & 1.00$\times$ \\
& + CUDA graphs and FP32 GPU VAE & 370.23 (2.70) & 630.08 (1.59) & 5.41$\times$ / 6.07$\times$ \\
 & + Dense ACT, fused norms, batched CFG & 295.91 (3.38) & 399.17 (2.51) & 6.77$\times$ / 9.57$\times$ \\
 & + VAE reuse and time precomputation & 262.29 (3.81) & 350.51 (2.85) & 7.64$\times$ / 10.90$\times$ \\
 & + Prefix batching, prefetch, fused gates & \textbf{229.62 (4.35)} & \textbf{283.25 (3.53)} & \textbf{8.73$\times$ / 13.49$\times$} \\
\lvbottomrule
\end{tabular*}
\end{table}

%% file: sections/03_experiments.tex
\FloatBarrier
\section{Experiments and Evaluation}
\label{sec:exp}

Our experimental program evaluates whether a single open-source pretrained Versal checkpoint can operate as a directly deployable, language-steerable generalist policy across heterogeneous embodiments and agentic workflows. Unless otherwise noted, all quantitative evaluations throughout this section are conducted with \textbf{Versal-9B}---our variant with the largest active parameter count---which offers a favorable balance of manipulation performance and inference speed, improving evaluation throughput across both simulation and real-robot suites; the sole exception is the few-shot adaptation benchmark (Section~\ref{sec:exp-dagger}), which uses \textbf{Versal-4B} for a fairer comparison against compact baselines such as $\pi_{0.5}$. Specifically, we validate five core capabilities: \emph{(i)}~single-checkpoint real-world multi-task evaluation across heterogeneous embodiments including YAM, Tianji, and LimX (Section~\ref{sec:exp-real-tasks}); \emph{(ii)}~atomic instruction following and zero-shot cross-embodiment transfer inside our diagnostic simulation benchmark (VersalScope), including RoboDojo-specialized baseline controls (Section~\ref{sec:exp-atomic}); \emph{(iii)}~few-shot SFT and DAgger adaptation on high-precision contact tasks (Section~\ref{sec:exp-dagger}); \emph{(iv)}~agentic dual-system closed-loop execution across both physical YAM workflows and unmodified full-horizon RoboDojo simulation (Section~\ref{sec:exp-real-agentic}); and \emph{(v)}~three targeted diagnostic ablations isolating contact-region steering, multilingual and instruction-format robustness, and dual-camera fixed-frame TCP action representations (Sections~\ref{sec:exp-ablation-a1}--\ref{sec:exp-ablation-a3}). 

\subsection{Real-world evaluation across tasks and embodiments}
\label{sec:exp-real-tasks}
\label{sec:exp-cross}
We evaluate Versal, Poke~Aurora~\citep{pokebotAurora2026}, Dream-1~\citep{dreamlabsDreamOne2026} and Ora~\citep{ora2026} on 22 physical manipulation tasks (Figure~\ref{fig:real-breakdown}). We use YAM as the reference platform. To test zero-shot transfer across embodiments, we also deploy Versal on Tianji and LimX. Neither robot contributed any training data to Versal, and we perform no fine-tuning on either platform.

\begin{figure}[!ht]
\centering
\input{sections/real_appendix}
\end{figure}

\paragraph{Four task families.}
The six pick-and-place tasks test whether the robot selects the requested object and releases it inside the correct container. The two precision manipulation tasks isolate different sources of error. Picking up a screw requires centering the fingertips on a small target, while inserting a pen requires controlling its orientation through release. The four semantic pick-and-place tasks test whether the robot follows spatial and ordering instructions. For side-by-side placement, the robot must identify two blocks by color and place one to the left or right of the other. For tape placement, it must slide the roll onto the specified peg (left, middle, or right). The other two tasks require stacking blocks or bowls in the specified color order. The ten bimanual and dynamic manipulation tasks test how the robot manages contact over time. In a pen handover, the receiving gripper must secure the pen before the other gripper releases it. When shaking a bottle, the robot must maintain its grasp through repeated changes in direction.
\vspace{-2mm}

\vspace{4pt}
\noindent\begin{minipage}[t]{0.53\linewidth}
\vspace{0pt}
\noindent\textbf{Transfer across embodiments.}\hspace{0.5em}Figure~\ref{fig:real-tasks} compares mean success across all 22 tasks. Versal ranks first on both YAM (92.7\%) and the two unseen embodiments (52.5\% overall, with 50.9\% on Tianji and 54.1\% on LimX). Poke~Aurora averages 86.4\% on YAM and 33.4\% across the unseen embodiments, followed by Dream-1 (73.2\% and 13.0\%) and Ora (54.1\% and 0.9\%). On Tianji and LimX, Versal averages 71.7\% and 90.0\% on pick-and-place tasks, compared with 44.0\% and 37.0\% on bimanual and dynamic tasks. We also deployed the same checkpoint on other platforms, including Astribot~S1 and Moz1. These deployments were qualitative.
\end{minipage}\hfill
\begin{minipage}[t]{0.41\linewidth}
\vspace{0pt}
\centering
\resizebox{\linewidth}{!}{%
\begin{tikzpicture}[x=1bp,y=1bp,every node/.style={inner sep=0pt,font=\sffamily\fontsize{7.8}{9}\selectfont,text=ink}]
  \draw[rulelight!70,line width=.55bp,rounded corners=3.5bp,fill=white] (0,0) rectangle (232,134);
  % --- Panel A: YAM ---
  \node[anchor=west,font=\sffamily\bfseries\fontsize{8.2}{9.5}\selectfont] at (8,125.5) {\textcolor{lvteal}{A}\enspace YAM};
  \draw[rulelight!55,line width=.4bp] (8,120) -- (224,120);
  \foreach \p in {0,25,50,75,100}{
    \draw[rulelight!45,densely dashed,line width=.35bp] ({66+1.32*\p},76.5) -- ({66+1.32*\p},117.5);
  }
  \foreach \y/\lbl/\val/\col in {112/Versal/92.7/lvteal,102/Poke Aurora/86.4/lvblue,92/Dream-1/73.2/lvterra,82/Ora/54.1/slotpurple}{
    \node[anchor=west,font=\sffamily\bfseries\fontsize{7.6}{9}\selectfont,text=ink] at (8,\y) {\lbl};
    \fill[\col,rounded corners=.6bp] (66,\y-2.9) rectangle ({66+1.32*\val},\y+2.9);
    \node[anchor=west,font=\sffamily\bfseries\fontsize{7.4}{9}\selectfont,text=ink] at ({66+1.32*\val+3.2},\y) {\val\%};
  }
  % --- Divider ---
  \draw[rulelight!75,line width=.45bp] (8,72.5) -- (224,72.5);
  % --- Panel B: Cross-embodiment ---
  \node[anchor=west,font=\sffamily\bfseries\fontsize{8.2}{9.5}\selectfont] at (8,64) {\textcolor{lvteal}{B}\enspace Cross-embodiment {\normalfont\sffamily\fontsize{7.1}{8.5}\selectfont\textcolor{muted}{(Tianji + LimX)}}};
  \draw[rulelight!55,line width=.4bp] (8,58.5) -- (224,58.5);
  \foreach \p in {0,25,50,75,100}{
    \draw[rulelight!45,densely dashed,line width=.35bp] ({66+1.32*\p},15) -- ({66+1.32*\p},56);
    \node[anchor=north,font=\sffamily\fontsize{6.8}{8}\selectfont,text=muted] at ({66+1.32*\p},12.2) {\p\%};
  }
  \foreach \y/\lbl/\val/\col in {50.5/Versal/52.5/lvteal,40.5/Poke Aurora/33.4/lvblue,30.5/Dream-1/13.0/lvterra,20.5/Ora/0.9/slotpurple}{
    \node[anchor=west,font=\sffamily\bfseries\fontsize{7.6}{9}\selectfont,text=ink] at (8,\y) {\lbl};
    \fill[\col,rounded corners=.6bp] (66,\y-2.9) rectangle ({66+max(1.5,1.32*\val)},\y+2.9);
    \node[anchor=west,font=\sffamily\bfseries\fontsize{7.4}{9}\selectfont,text=ink] at ({66+max(1.5,1.32*\val)+3.2},\y) {\val\%};
  }
\end{tikzpicture}}

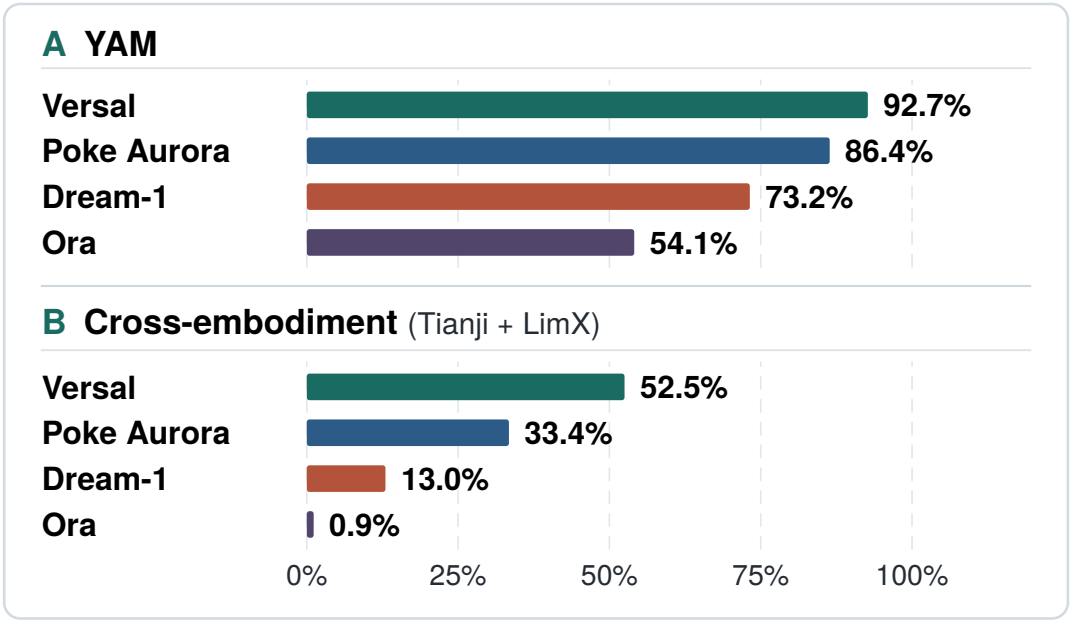
\captionof{figure}{\textbf{Mean task success.} Each task success rate is based on 10 trials per method and robot. (A) We average the 22 task success rates on YAM. (B) We compute the same mean on Tianji and LimX, then weight the two robots equally.}\label{fig:real-tasks}
\end{minipage}
\vspace{4pt}

\FloatBarrier
\subsection{Atomic instruction following and zero-shot cross-embodiment transfer on VersalScope}
\label{sec:exp-atomic}
\label{sec:sim-bench}
\label{sec:sim-robodojo-control}

\paragraph{VersalScope Benchmark Design.}
Existing simulation suites, including full-episode RoboDojo~\citep{robodojo2026} and standard tabletop benchmarks, suffer from three limitations that reward narrow benchmark overfitting over genuine generalist steerability:
\begin{itemize}
  \item \textbf{Reasoning--control conflation.} Full-horizon episodes bundle multi-step planning, counting, and sequence memory with low-level visuomotor control, so benchmark fine-tuning often encourages episode memorization while degrading faithful adherence to novel atomic instructions.
  \item \textbf{Single-instruction visual shortcutting.} Most benchmarks bind a single fixed instruction to each layout and judge only the terminal state, letting policies shortcut via visual scene recognition while leaving execution manner unchecked (such as pushing a block directly with the gripper versus using a cup as an improvised tool, or lifting a loaded board steadily versus tilting it to slide the load off).
  \item \textbf{Single-embodiment lock-in.} Original RoboDojo evaluates exclusively on a single robot (ARX~X5), preventing zero-shot cross-embodiment evaluation (joint-space policies cannot transfer to non-ARX arms at all) and leaving cross-robot generalization of a single pretrained checkpoint untested.
\end{itemize}

To isolate diverse atomic instruction following and zero-shot cross-embodiment transfer, we redesign RoboDojo~\citep{robodojo2026} into \href{https://github.com/LatentVerseTech/VersalScope}{\textbf{VersalScope}} (Figure~\ref{fig:vf05}; full 42-scene atomic task catalog in Appendix~\ref{app:dojoscope-gallery}). We decompose all 42 RoboDojo scenes (54 native variants, including all 12 \texttt{random} layouts) into 360 memory-free atomic subtasks with three layouts each (1,080 ARX~X5 trials), including 47 error-recovery subtasks initialized from intermediate failure states. Each trial starts immediately before the requested action via native reset or a physical prefix trajectory so the current RGB views, proprioception, and one concise English instruction uniquely specify the goal. Referenced against the public RoboDojo ARX~X5 training set across 37 scenes, the 360 subtasks split evenly into 180 IID and 180 Instruction-OOD cases. IID subtasks match native scene--action pairs from that training set, whereas Instruction-OOD subtasks introduce novel manipulation manners, destination or prohibition constraints, same-scene counterfactuals, or five held-out scenes absent from RoboDojo training (Appendix~\ref{app:dojoscope-gallery}). Across these splits, VersalScope spans 18 primary atomic actions (Figure~\ref{fig:vf05}b), grouped into five physical families for analysis, and four multi-label language axes: \emph{object \& cue grounding}, \emph{target destination}, \emph{manipulation manner \& prohibitions}, and \emph{outcome \& state retention}, paired with 31 same-scene counterfactual pairs that attach contrasting instructions to identical initial views (Figure~\ref{fig:vf05}a) to directly prevent visual shortcutting.

\par\smallskip
\noindent\begin{minipage}{\linewidth}
\centering
\includegraphics[width=0.96\linewidth]{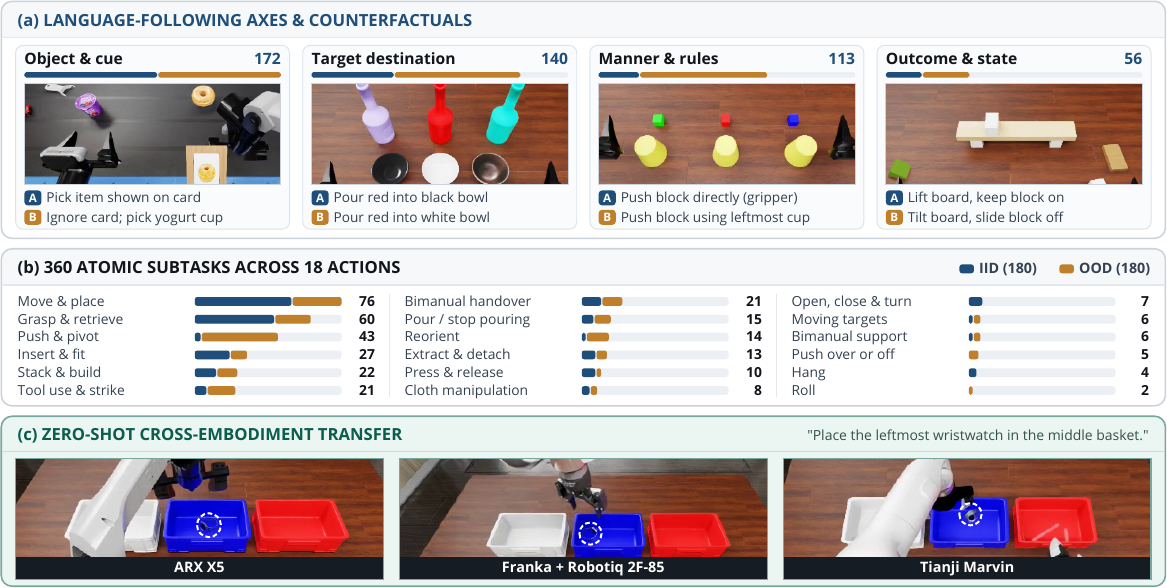}
\captionof{figure}{\textbf{VersalScope benchmark overview.} \textbf{(a)} Four multi-label language-following axes with exact IID/OOD counts and same-scene counterfactual pairs from identical initial views. \textbf{(b)} Complete coverage of all 360 atomic subtasks (180 IID / 180 OOD across 42 scenes) across all 18 primary actions. \textbf{(c)} Zero-shot cross-embodiment transfer of 120 shared subtasks across ARX~X5, Franka~2F-85, and Tianji~Marvin.}\label{fig:vf05}
\end{minipage}
\par\smallskip

To evaluate cross-embodiment transfer without updating policy weights, we port a balanced 120-subtask shared subset (60 IID and 60 Instruction-OOD covering all 42 scene families and all 18 action categories; 360 trials per robot) to two additional dual-arm configurations, Franka with Robotiq 2F-85 grippers and Tianji Marvin (Figure~\ref{fig:vf05}c), fixing the checkpoint, instruction, initial layout, unified control-step budget (256 / 512 / 768 steps), and success criteria across all three embodiments. To decouple behavioral adherence from terminal precision, VersalScope reports both trajectory-level Instruction Following (IF, 0--100), which checks contacts and object motion to verify the requested object, manner, direction, and prohibitions, and programmatic Task Success Rate (SR, \%).

\paragraph{Pretrained Model Comparisons on VersalScope.}
Table~\ref{tab:dojoscope-vla} compares our single pretrained Versal checkpoint, evaluated directly with no RoboDojo post-training or VersalScope fine-tuning, against six open-source and API manipulation baselines across all 1,800 VersalScope trials (1,080 ARX~X5, 360 Franka, and 360 Tianji), presenting trajectory-level Instruction Following (IF) first followed by Task Success Rate (SR). All five open-source baselines (WorldScape 2.5-Preview, Motubrain 2.0, VPP2, WALL-OSS-1.0-lite, and Era0) use checkpoints fine-tuned specifically on RoboDojo ARX~X5. Even on ARX~X5 IID subtasks, where RoboDojo fine-tuned baselines reach 30.5--34.6 IF and 20.6\%--24.8\% SR, pretrained Versal leads at \textbf{38.6 IF / 28.7\% SR} (+4.0\,pts IF and +3.9\,pp SR over the strongest fine-tuned baseline WorldScape~2.5-Preview), while every external baseline drops steeply on Instruction-OOD (3.1--11.4 IF and 1.9\%--6.5\% SR). Without RoboDojo post-training, Versal leads ARX overall (\textbf{27.8 IF / 19.0\% SR}) and tops Instruction-OOD at 17.0 IF (+5.6\,pts over the strongest baseline) and 9.3\% SR (+2.8\,pp / +43\% relative over the strongest baseline WorldScape at 6.5\%).

\input{tables/dojoscope_vla}

The contrast widens sharply under zero-shot cross-embodiment transfer. Joint-space policies (WorldScape~2.5-Preview and Motubrain~2.0) cannot execute on non-ARX kinematics at all, while open-source EEF baselines drop to 6.4--10.0 IF (2.2\%--4.2\% SR) on Franka and 5.0--12.1 IF (3.1\%--5.3\% SR) on Tianji Marvin. Without embodiment-specific adaptation, Versal reaches \textbf{21.4 IF / 9.7\% SR} on Franka (2.1$\times$--3.3$\times$ higher IF and 2.3$\times$--4.4$\times$ higher SR than open-source EEF baselines) and \textbf{16.0 IF / 9.2\% SR} on Tianji Marvin (with 12.5 IF / 6.1\% SR on Instruction-OOD), winning all 18 of the 18 IF and SR columns across the entire table.

\paragraph{Atomic Capability Analysis.}
Breaking down the 1,800 trials along VersalScope's atomic axes separates genuine pretraining generalization from benchmark overfitting. On ARX~X5, RoboDojo fine-tuned baselines remain competitive on familiar IID object cues (30.0--37.5 vs.\ Versal's 36.3 IF), yet Versal is the only policy leading all four language axes on both ARX Instruction-OOD and cross-embodiment transfer: it nearly doubles the best baseline on ARX \emph{target destination} completion (10.2\% vs.\ 6.0\% SR; 21.9 vs.\ $\le$14.1 IF), leads the five scenes absent from RoboDojo training (19.3\% vs.\ 14.8\% ARX SR), and excels on \emph{error-recovery} subtasks (24.8\% vs.\ $\le$15.6\% ARX SR; 11.7\% vs.\ $\le$5.0\% cross-body SR).

Across the five atomic action families, Versal leads OOD and cross-body transfer on \emph{pick, grasp \& place} (23.0\% ARX OOD and 19.4\% cross-body SR), \emph{articulated, pose \& deformable} tasks (32.5 IF / 11.9\% SR cross-body; 41.9 IF / 23.9\% SR on ARX), and OOD-heavy \emph{non-prehensile pushing} (14.0 vs.\ $\le$5.3 ARX IF). On \emph{assembly \& stacking}, Versal also surpasses RoboDojo fine-tuned WorldScape on ARX completion (10.0\% vs.\ 8.7\% SR), whereas under cross-embodiment transfer every external EEF baseline drops to 0.0\% SR while Versal still reaches 8.0 IF / 4.6\% SR. Conversely, standalone policies remain most constrained on \emph{bimanual, tool \& dynamic} coordination (where Versal reaches 11.7\% ARX and 2.8\% cross-body SR versus $\le$5.6\% and $\le$0.9\% for baselines), millimeter-tight cross-body insertion, and dual-sided \emph{same-scene counterfactual} consistency (at most 2 of 93 paired ARX layouts satisfy both contrasting prompts at IF=100), motivating both few-shot precision adaptation in Section~\ref{sec:exp-dagger} and agentic dual-system execution in Section~\ref{sec:exp-real-agentic}.

\FloatBarrier
\subsection{Few-shot adaptation for precision manipulation}
\label{sec:exp-dagger}

\begin{figure}[!ht]
\centering
\vspace{2mm}
\begin{minipage}{.84\linewidth}
\centering
{\sffamily\footnotesize\bfseries
\makebox[.25\linewidth]{(a) Peg insertion}%
\makebox[.25\linewidth]{(b) Earplug packing}%
\makebox[.25\linewidth]{(c) Bottle opening}%
\makebox[.25\linewidth]{(d) Chip transfer}\par}\vspace{2pt}
\includegraphics[width=\linewidth]{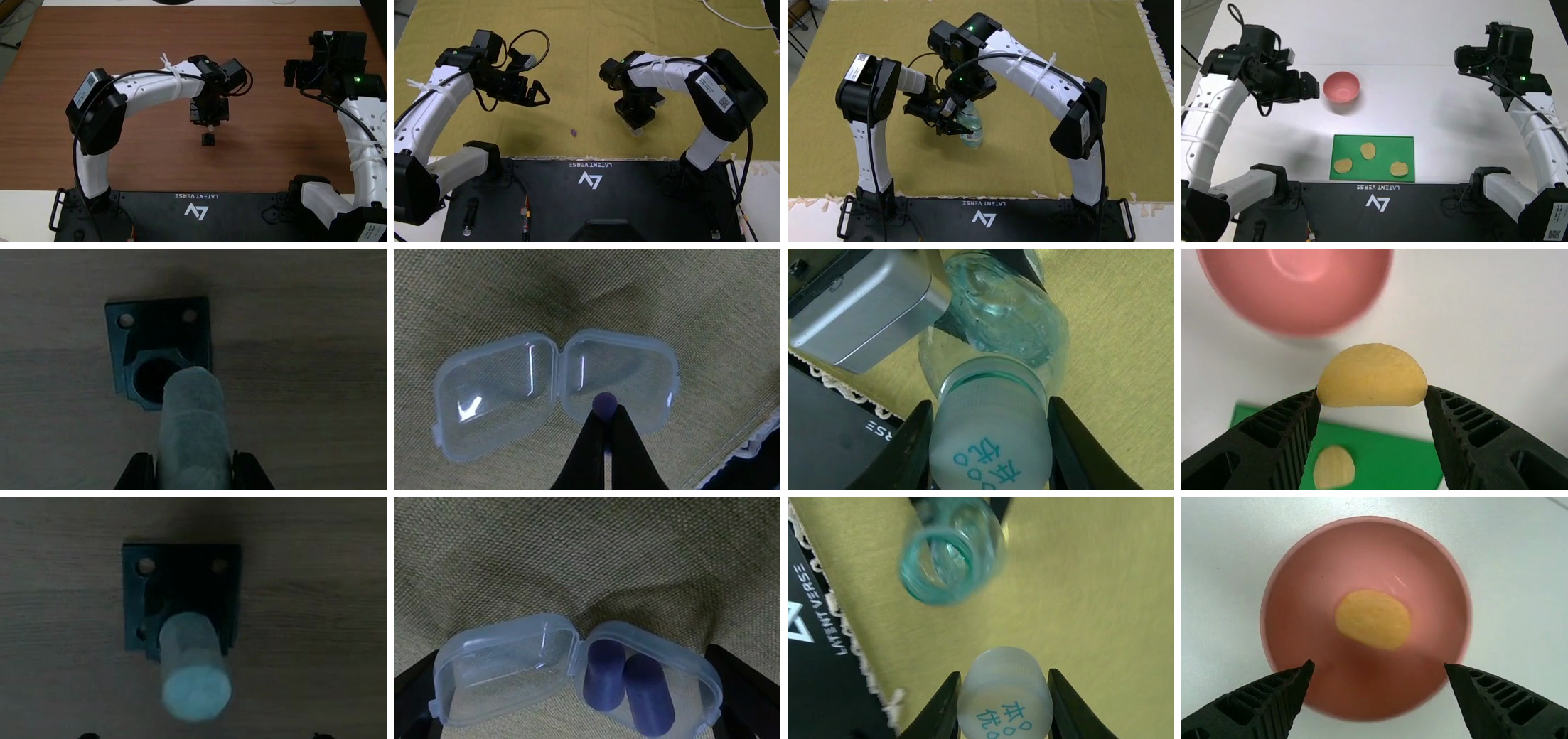}
\end{minipage}
\vspace{3mm}
\caption{\textbf{Precision manipulation on YAM.} The overhead view shows the arm configuration. Wrist views show the critical contact and its outcome, from the peg seated in the hole to the intact chip in the bowl.}
\label{fig:precision-contact}
\end{figure}

Section~\ref{sec:exp-real-tasks} shows that the pretrained Versal policy can already pick up a screw and insert a pen into a holder in zero-shot trials. How quickly can it adapt when success depends on finer control throughout contact? We study four tasks on YAM (Figure~\ref{fig:precision-contact}). In zero-shot trials, Versal often reaches the final alignment stage but fails to complete the precise contact required for task success. In peg insertion, even a small tilt can catch the peg on the rim, so the gripper must maintain alignment as the peg descends. In earplug packing, both plugs must land inside the case and clear the hinge for the lid to close. Bottle opening requires one gripper to steady the bottle while the other turns the cap without slipping. In chip transfer, the gripper must hold a thin potato chip firmly enough to carry it to the bowl yet gently enough to leave it intact. 

\vspace{-2mm}
\paragraph{Precision manipulation with limited data.}
To ensure a fairer comparison against smaller baselines such as $\pi_{0.5}$---and avoid masking underlying policy capability with a larger parameter count---we conduct all few-shot adaptation experiments with \textbf{Versal-4B} (which also achieves 58.1\,ms/chunk inference latency without CFG; Table~\ref{tab:infer-latency}). With 1,000 optimization steps and an average of 14.8 minutes of active training data per task, Versal-4B achieves a \textbf{mean success rate of 91.3\%} across the four tasks (Figure~\ref{fig:vf09}). We start from the same pretrained Versal-4B checkpoint and use 10 demonstrations per task for supervised fine-tuning (SFT), supplemented with 0, 10, 20, or 40 human corrections collected via DAgger~\citep{dagger2011}. We evaluate each model in 20 trials per task at each setting, including zero-shot evaluation. With 40 corrections per task, Versal-4B achieves 85\% success on peg insertion with 6.2 minutes of active training data, 85\% on earplug packing with 17.3 minutes, 100\% on bottle opening with 24.3 minutes, and 95\% on chip transfer with 11.4 minutes. 
\vspace{1.5mm}

\input{tables/dagger_results}

\FloatBarrier
\subsection{Agentic Dual-System Execution in Real World and Simulation}
\label{sec:exp-real-agentic}
We extend the evaluations in Sections~\ref{sec:exp-real-tasks} and~\ref{sec:exp-atomic} to longer sequences on YAM and in RoboDojo. We compare direct control by \mbox{GPT-6.3-Astra} with the asynchronous Astra + Versal system (Section~\ref{sec:method-agentic}), in which Astra plans and monitors progress while Versal executes each subtask.

\vspace{-3mm}
\paragraph{Desk tidying on YAM.}
YAM puts a medicine bottle in a box, discards a tissue and a face mask, closes the laptop, and returns the mouse to its pad (Figure~\ref{fig:yam-agentic}). Astra alone completes the task in 208.0\,s. With Versal, completion time falls to 131.0\,s, a reduction of \textbf{77.0\,s (37.0\%)}.

\par\smallskip
\noindent\begin{minipage}{\linewidth}
\centering

\resizebox{.94\linewidth}{!}{%
\begin{tikzpicture}[x=1bp,y=1bp,every node/.style={inner sep=0pt,font=\sffamily\fontsize{8.5}{10}\selectfont,text=muted}]
  \node[anchor=north west] at (0,0) {\includegraphics[width=486bp]{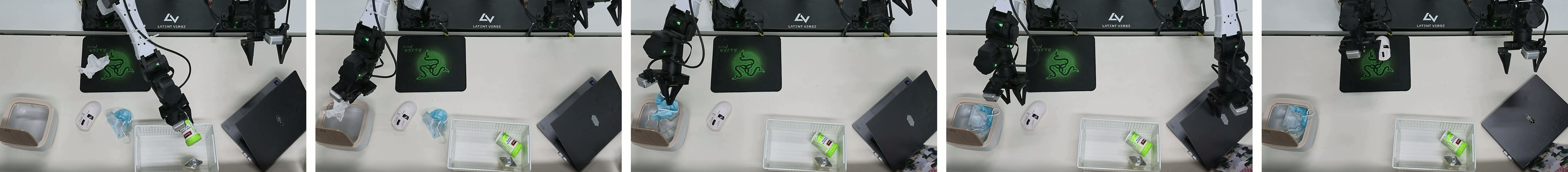}};
  \foreach \x/\num/\action in {47.47/01/Store the bottle,194.12/02/Discard the tissue and mask,340.76/03/Close the laptop,438.53/04/Return the mouse}{
    \node[font=\sffamily\bfseries\fontsize{8.4}{10}\selectfont] at (\x,8.7) {\textcolor{lvteal}{\num}\enspace\action};}
  \foreach \x/\w in {0/94.94,97.77/192.71,293.30/94.94,391.06/94.94}{
    \draw[lvteal!63,line width=.85bp] (\x,1.7)--++(\w,0);}
  \node[anchor=west,font=\sffamily\bfseries\fontsize{8.6}{10}\selectfont] at (0,-65.25) {Task completion time};
  \draw[rulelight,line width=.4bp] (92,-65.25)--(486,-65.25);
  \foreach \y/\method/\colorname/\secs in {-78.25/Astra alone/lvslate/208.0,-92.25/Astra + Versal/lvteal/131.0}{
    \node[anchor=west] at (0,\y) {\method};
    \fill[rulelight!28] (71,\y-3.1) rectangle (335,\y+3.1);
    \fill[\colorname] (71,\y-3.1) rectangle ({71+264*(\secs/208)},\y+3.1);
    \node[anchor=east,font=\sffamily\bfseries\fontsize{8.6}{10}\selectfont,text=\colorname] at (375,\y) {\secs\,s};}
  \draw[rulelight,line width=.5bp] (389,-73.25)--(389,-97.25);
  \node[text=lvteal,font=\sffamily\bfseries\fontsize{10.5}{12}\selectfont] at (438,-78.75) {37.0\% less time};
  \node[font=\sffamily\fontsize{8.5}{10}\selectfont] at (438,-91.75) {77.0\,s saved};
\end{tikzpicture}}
\captionof{figure}{\textbf{Desk tidying on YAM.} Five overhead views show the four subtasks in sequence. The bars compare the time to complete the full sequence.}
\vspace{-2mm}
\label{fig:yam-agentic}
\end{minipage}
\par\smallskip

\paragraph{Full-horizon RoboDojo simulation.}
To assess dual-system scaling across multi-stage tasks, we evaluate a pretrained Versal checkpoint inside Agentic Astra + Versal against Pure GPT-6.3-Astra across all 42 original RoboDojo tasks with 3 layouts each (126 full episodes), following the asynchronous dual-system setup in Section~\ref{sec:method-agentic} (Figure~\ref{fig:robodojo-agentic}a). Across all 126 episodes, Agentic Astra + Versal lifts completion rate from 45/126 (35.7\%) to \textbf{55/126 (43.7\%)}, raises the mean task score from 43.7 to \textbf{54.2}, reduces mean completion time from 205.0\,s to 141.3\,s (\textbf{1.45$\times$ speedup}), and cuts VLM calls by 45\% (22.2 vs.\ 40.3 calls/episode) (Figure~\ref{fig:robodojo-agentic}b). Beyond forward task execution, the same dual-system framework can also perform reverse reset actions that return completed scenes to their initial configurations, offering a natural path toward unattended forward--reset loops and continuous self-improvement by harvesting agent interventions for post-training (Sections~\ref{sec:method-agentic} and~\ref{sec:exp-dagger}).

\par\smallskip
\noindent\begin{minipage}{\linewidth}
\centering
\includegraphics[width=.95\linewidth]{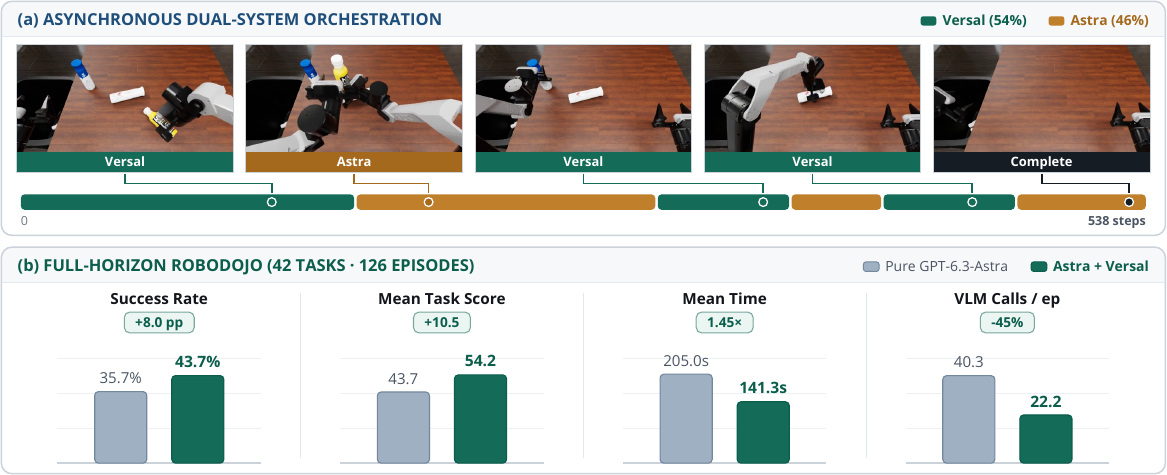}
\vspace{2mm}
\captionof{figure}{\textbf{Full-horizon RoboDojo dual-system orchestration and comparison.} \textbf{(a)} Recorded rollout (\texttt{put\_bottles\_into\_dustbin}, 538 steps): Versal executes 54\% of steps while GPT-6.3-Astra steps in briefly for fine alignment and phase transitions. \textbf{(b)} Full-horizon comparison across 42 original tasks $\times$ 3 layouts (126 episodes): success rate, unweighted mean task score, mean time ($1.45\times$ speedup), and VLM calls ($-45\%$).}
\vspace{2mm}
\label{fig:robodojo-agentic}
\end{minipage}
\par\smallskip

\FloatBarrier
\subsection{Targeted ablations and diagnostic studies}
\label{sec:exp-ablations}
To dissect the design mechanisms behind Versal's fine-grained behavioral steerability, cross-lingual robustness, and dual-camera cross-embodiment transfer, we conduct three targeted diagnostic studies below.

\subsubsection{Language-steered motion and behavior control}
\label{sec:exp-ablation-a1}
We pair instructions that name the same object in the same scene but ask the robot to move differently.

\par\smallskip
\noindent\begin{minipage}{\linewidth}
\begin{minipage}[t]{.54\linewidth}
\vspace{0pt}
\newcommand{\steerframe}[2]{\begin{minipage}{.325\linewidth}\centering
\includegraphics[viewport=#1,clip,width=\linewidth]{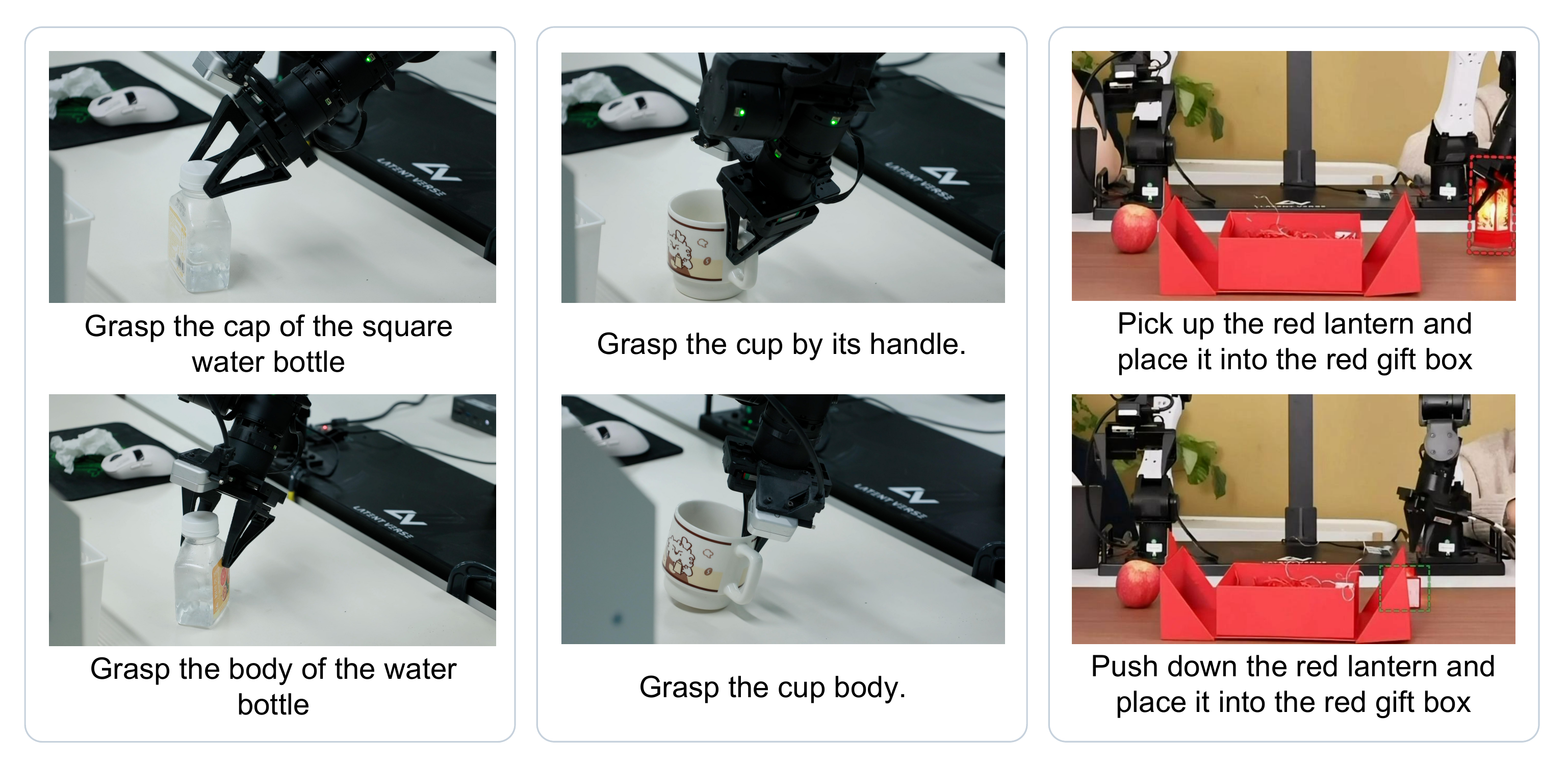}\par
{\sffamily\footnotesize #2\par}\end{minipage}}
\steerframe{48 437 464 670}{Bottle cap}\hfill
\steerframe{529 437 945 670}{Cup handle}\hfill
\steerframe{1010 438 1426 671}{Place upright}\par\vspace{4pt}
\steerframe{48 114 464 347}{Bottle body}\hfill
\steerframe{529 114 945 347}{Cup body}\hfill
\steerframe{1010 114 1426 347}{Tip, then place flat}
\captionof{figure}{\textbf{Paired instructions.} The first two pairs change the grasp point. The third changes both the motion and the final orientation of the lantern.}\label{fig:vf10}
\end{minipage}\hfill
\begin{minipage}[t]{.43\linewidth}
\vspace{0pt}
\captionof{table}{\textbf{Success by task.} We ran 10 trials per policy and task, split equally between two instructions. Each task has equal weight in the mean.}\label{tab:a1-steering}
{\lvtabstyle\setlength{\tabcolsep}{2pt}
\begin{tabularx}{\linewidth}{l*{4}{>{\centering\arraybackslash}X}}
\lvtoprule
\textbf{Policy} & \textbf{Bottle} & \textbf{Cup} & \textbf{Lantern} & \textbf{Mean} \\
\lvmidrule
\textbf{Versal (ours)} & \textbf{100\%} & \textbf{80\%} & \textbf{100\%} & \textbf{93.3\%} \\
\lvrowrule
Dream-1 & 50\% & 40\% & 50\% & 46.7\% \\
\lvrowrule
Poke~Aurora & 50\% & 60\% & 50\% & 53.3\% \\
\lvbottomrule
\end{tabularx}\par}
\smallskip
\small\RaggedRight
Versal achieved \textbf{93.3\%} mean success, compared with 53.3\% for Poke~Aurora and 46.7\% for Dream-1.
\end{minipage}
\end{minipage}
\par\smallskip

\begin{itemize}
\item \textbf{Grasp location and manipulation strategy.} We ask the robot to grasp the bottle by its cap or body and the cup by its handle or body (Figure~\ref{fig:vf10}). For the red lantern, the two instructions specify the same gift box but different ways to place the lantern. The robot must either keep it upright as it lowers it into the box or tip it over first and lay it flat inside. A trial succeeds only if the robot uses the requested method and completes the task (Table~\ref{tab:a1-steering}). Versal achieved 100\% success on both the bottle and lantern tasks. It grasped the bottle by the cap or body as instructed and either placed the lantern upright in the box or tipped it over before laying it flat inside. Poke~Aurora and Dream-1 each achieved 50\% on both tasks. When asked to grasp the cup by its handle or body, Versal achieved 80\% success, compared with 60\% for Poke~Aurora and 40\% for Dream-1.
\item \textbf{Approach direction, gripper orientation, and arm choice.} We vary the approach to rigid and deformable objects while keeping the target fixed. For example, when grasping clothing \emph{from the side} or \emph{from above}, we check the direction of travel before contact and how the fingers align with the fabric as they close. Separate instructions specify which arm should act and whether the other arm should hold its position or return home.
\end{itemize}

\subsubsection{Language-format and multilingual robustness}
\label{sec:exp-ablation-a2}

\noindent\begin{minipage}[t]{0.46\linewidth}
\vspace{0pt}
We evaluate how robustly Versal executes semantically identical manipulation instructions across six linguistic formats without prompt translation or tuning: Chinese (ZH), English (EN), Japanese (JA), Chinese--English code-switched (Mixed), Portuguese (PT), and Russian (RU). To prevent visual shortcuts, all three tabletop tasks include multiple distractor objects, with 20 trials per task under each format (protocols and full translated prompt sets in Appendix~\ref{app:a2-prompts}).

\smallskip
Figure~\ref{fig:vf-a2} summarizes the aggregated mean success rate and across-task standard deviation. English (91.7\%), Mixed (90.0\%), Chinese (88.3\%), and Japanese (86.7\%) perform virtually identically, whereas lower-resource Russian (81.7\%) and Portuguese (73.3\%) show lower mean success and wider variance. Together, these results demonstrate Versal's robustness across diverse languages and instruction formats, indicating that language-aligned action training naturally preserves much of the pretrained VLM's vision--language semantic alignment.
\end{minipage}\hfill
\begin{minipage}[t]{0.51\linewidth}
\vspace{0pt}
\centering
\includegraphics[width=\linewidth]{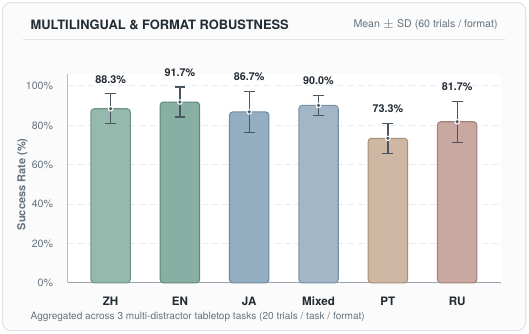}
\captionof{figure}{\textbf{Aggregated multilingual and format robustness.} Mean success rate and across-task SD over three multi-distractor tabletop tasks (20 trials/task, 60 trials/format): right-arm bread placement (\emph{``Use the right arm to put the bread into the blue bowl''}), bimanual handover (\emph{``Pick up the black pen with the left arm and hand it over to the right arm''}), and eraser pushing (\emph{``Push the white whiteboard eraser from the left side of the table to the right side''}); full 6-format prompts in Appendix~\ref{app:a2-prompts}.}\label{fig:vf-a2}
\end{minipage}
\vspace{4pt}

\subsubsection{Action-space design ablation}
\label{sec:exp-ablation-a3}
To identify which action space best serves as a universal cross-embodiment representation balancing semantic grounding and fine-grained precision, we compare four training settings on a single embodiment (YAM, since robot-specific joint targets do not transfer across morphologies): \emph{(1)}~\texttt{Head-Camera-EEF} only, \emph{(2)}~\texttt{Head-Camera-EEF + Joint}, \emph{(3)}~\texttt{Wrist-TCP-Relative-EEF + Joint}, and \emph{(4)}~our proposed \texttt{Head-Camera-EEF + Wrist-Camera-EEF}. Throughout, ``$+$'' denotes co-training the action expert to predict both action representations jointly in parallel from the same shared backbone; at evaluation time, we execute each predicted action head individually to isolate its behavior.

\par\smallskip
\noindent\begin{minipage}{\linewidth}
\centering
\includegraphics[width=0.9\linewidth]{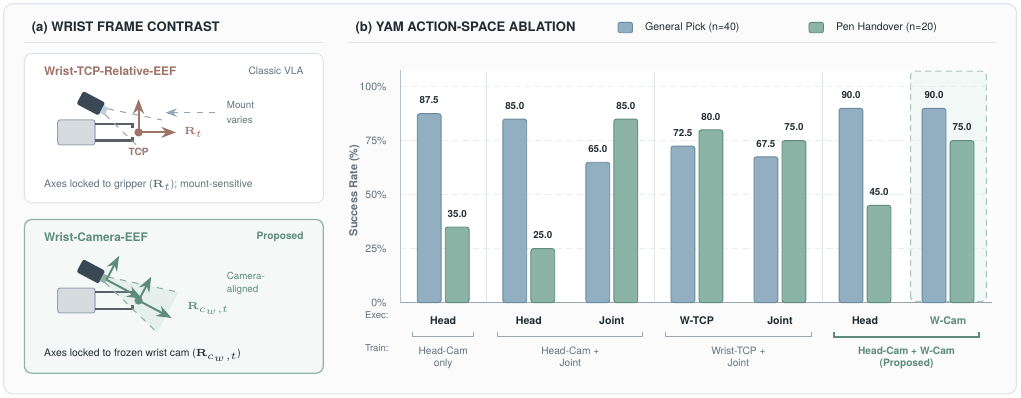}
\captionof{figure}{\textbf{Action-space design ablation on YAM.} Left: geometric difference between classic \texttt{Wrist-TCP-Relative-EEF} (locked to gripper TCP axes) and proposed \texttt{Wrist-Camera-EEF} (aligned with the frozen chunk-start wrist-camera frame). Right: success rates (\%) across all evaluated output heads under four co-training settings on General Pick (semantic grounding, 40 trials across 10 objects with distractors) and Pen Handover (fine precision, 20 trials without distractors). Detailed protocols appear in Appendix~\ref{app:a3-protocol}.}\label{fig:vf-a3}
\end{minipage}
\par\smallskip

Let $\mathbf{p}_{t}\in\mathbb{R}^3$ and $\mathbf{R}_{t}\in SO(3)$ denote the fingertip TCP position and orientation in the robot base frame at chunk start $t$, and let $\mathbf{R}_{c_h,t}$ and $\mathbf{R}_{c_w,t}$ denote the base-frame orientations of the primary head camera and wrist camera frozen at chunk start $t$. For future step $t{+}k$, the three end-effector representations separate translation and rotation increments as follows:
\begin{align}
  \text{Head-Camera-EEF:}\quad & \Delta\mathbf{p}^{\text{head}}_{t\to t+k} = \mathbf{R}_{c_h,t}^{\top}(\mathbf{p}_{t+k}-\mathbf{p}_t), & \Delta\mathbf{R}^{\text{head}}_{t\to t+k} &= \mathbf{R}_{c_h,t}^{\top}\bigl(\mathbf{R}_{t+k}\mathbf{R}_t^{\top}\bigr)\mathbf{R}_{c_h,t}, \nonumber \\
  \text{Wrist-TCP-Relative-EEF:}\quad & \Delta\mathbf{p}^{\text{tcp}}_{t\to t+k} = \mathbf{R}_{t}^{\top}(\mathbf{p}_{t+k}-\mathbf{p}_t), & \Delta\mathbf{R}^{\text{tcp}}_{t\to t+k} &= \mathbf{R}_{t}^{\top}\mathbf{R}_{t+k}, \label{eq:action-space-ablation} \\
  \text{Wrist-Camera-EEF:}\quad & \Delta\mathbf{p}^{\text{wcam}}_{t\to t+k} = \mathbf{R}_{c_w,t}^{\top}(\mathbf{p}_{t+k}-\mathbf{p}_t), & \Delta\mathbf{R}^{\text{wcam}}_{t\to t+k} &= \mathbf{R}_{c_w,t}^{\top}\bigl(\mathbf{R}_{t+k}\mathbf{R}_t^{\top}\bigr)\mathbf{R}_{c_w,t}. \nonumber
\end{align}
Here, \texttt{Head-Camera-EEF} expresses future TCP motion in the frozen primary head camera frame. \texttt{Wrist-TCP-Relative-EEF} is the classic relative-EEF representation widely used in prior generalist policies, expressing future motion directly in the local fingertip frame $\mathbf{R}_t$. In contrast, following camera-centric action unification~\citep{camx2027}, our proposed \texttt{Wrist-Camera-EEF} expresses the exact same physical fingertip increment in the frozen wrist-camera optical frame $\mathbf{R}_{c_w,t}$ (Figure~\ref{fig:vf-a3}, left). Because wrist-camera mounting poses vary widely across robots, identical local \texttt{Wrist-TCP-Relative-EEF} deltas project into inconsistent image-plane motions across embodiments, whereas \texttt{Wrist-Camera-EEF} aligns action axes directly with the observed wrist view for cross-embodiment visual robustness.

We evaluate every trained output head on two complementary benchmarks (protocols in Appendix~\ref{app:a3-protocol}): \emph{General Pick} (40 trials across 10 semantic target objects on a cluttered tabletop with distractors) and \emph{Pen Handover} (20 trials grasping a thin pen and handing it to the other arm without distractors). As shown in Figure~\ref{fig:vf-a3} (right), training with \texttt{Head-Camera-EEF} alone achieves strong semantic accuracy (87.5\% on General Pick) but low terminal precision (35.0\% on Pen Handover). Co-training \texttt{Head-Camera-EEF + Joint} reveals a clear view-attention split within the exact same model: executing the \texttt{Head-Camera-EEF} head maintains high semantic accuracy (85.0\%) with weak precision (25.0\%), whereas executing its \texttt{Joint} head reverses to high precision (85.0\%) alongside severe semantic errors under distractors (65.0\%). A parallel pattern appears under \texttt{Wrist-TCP-Relative-EEF + Joint}, where executing \texttt{Wrist-TCP-Relative-EEF} (72.5\% Pick / 80.0\% Handover) closely mirrors executing \texttt{Joint} (67.5\% / 75.0\%). This divergence stems from camera reliance: \texttt{Head-Camera-EEF} attends primarily to the global head view---supporting semantic disambiguation while suffering under head-view occlusions and coarse close-range contact---whereas \texttt{Wrist-TCP-Relative-EEF} and \texttt{Joint} attend primarily to the close-up wrist view, improving fine manipulation but misidentifying targets when the target lies outside the narrow wrist field of view.

Co-training our proposed \texttt{Head-Camera-EEF + Wrist-Camera-EEF} resolves this trade-off by compelling the policy to fuse both primary and wrist visual streams simultaneously. Even executing its \texttt{Head-Camera-EEF} head improves to 90.0\% on General Pick and 45.0\% on Pen Handover (+10.0\,pp precision over \texttt{Head-Camera-EEF} only). More importantly, executing the \texttt{Wrist-Camera-EEF} head achieves 90.0\% on General Pick and 75.0\% on Pen Handover---matching the top semantic performance (+17.5\,pp over classic \texttt{Wrist-TCP-Relative-EEF} and +25.0\,pp over \texttt{Joint}) while preserving high fine-manipulation precision (+40.0\,pp over \texttt{Head-Camera-EEF} only), with zero embodiment-specific joint channels.

%% file: sections/real_appendix.tex
\includegraphics[page=1,width=.86\linewidth]{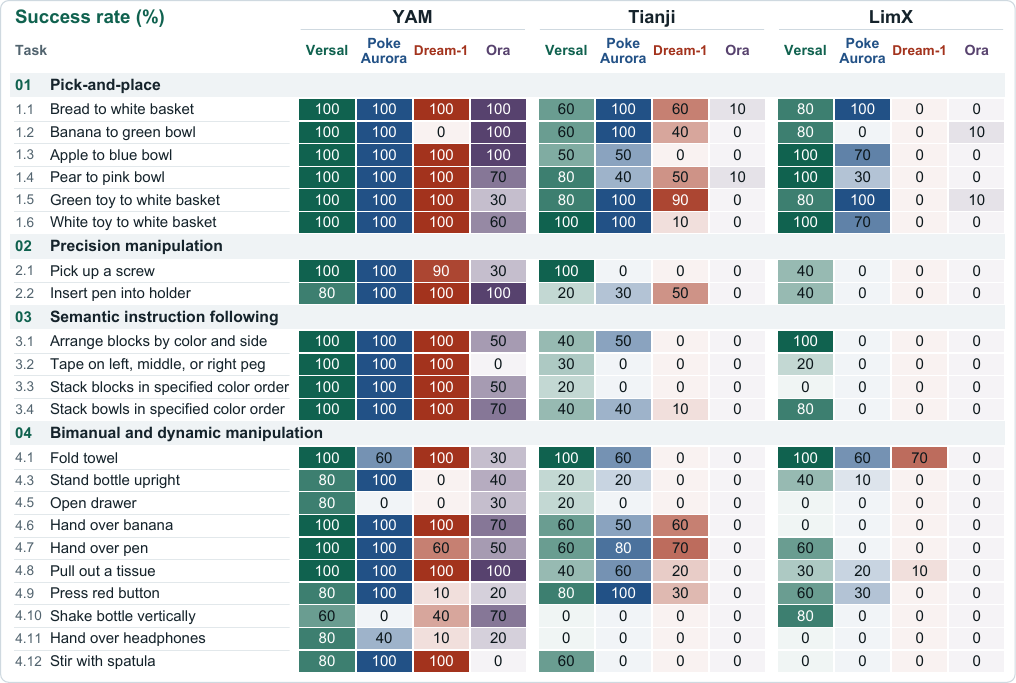}\par
\vspace{2pt}
\includegraphics[width=.86\linewidth]{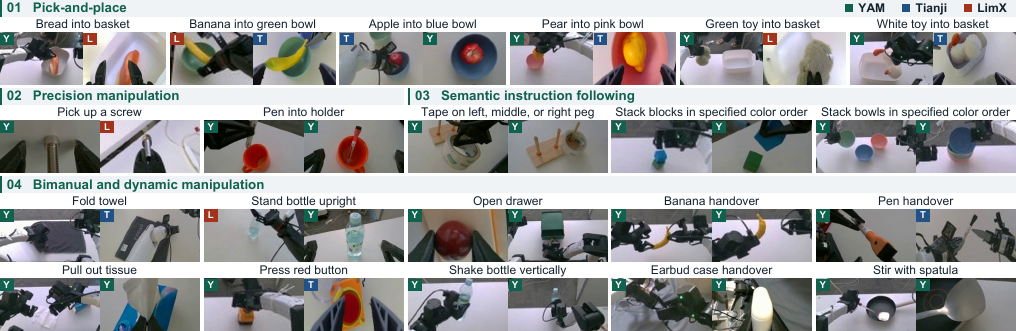}
\caption{\textbf{Success rates by task and robot.}
\textbf{Top.} Each cell reports the success rate (\%) over 10 trials for one method, task, and robot. \textbf{Bottom.} The 42 frames illustrate 21 tasks, Y, T and L denote YAM, Tianji and LimX.}
\label{fig:real-breakdown}

%% file: tables/dojoscope_vla.tex
\begin{table}[!ht]
\centering
\caption{\textbf{VersalScope model comparison (1,800 trials per model).} Trajectory-level \textbf{Instruction Following (IF, 0--100)} and \textbf{Task Success Rate (SR, \%)} across ARX~X5 (1,080), Franka~2F-85 (360), and Tianji~Marvin (360). All five open-source baselines use RoboDojo fine-tuned weights; \textbf{Versal} uses a single pretrained checkpoint without RoboDojo post-training.}\label{tab:dojoscope-vla}
\lvtabstyle\sz{7.8}{9.8}\setlength{\tabcolsep}{3.5pt}\renewcommand{\arraystretch}{1.14}
\begin{tabularx}{\linewidth}{@{}>{\RaggedRight\arraybackslash}X l @{\hspace{9pt}} rrr @{\hspace{10pt}} rrr @{\hspace{10pt}} rrr@{}}
\lvtoprule
\rowcolor{shade} & & \multicolumn{3}{c}{\textbf{ARX X5} (1,080)} & \multicolumn{3}{c}{\textbf{Franka 2F-85} (360)} & \multicolumn{3}{c}{\textbf{Tianji Marvin} (360)} \\
\cmidrule(lr){3-5}\cmidrule(lr){6-8}\cmidrule(lr){9-11}
\rowcolor{shade}\textbf{Model} & \textbf{Action / Regime} & \textbf{IID} & \textbf{OOD} & \textbf{All} & \textbf{IID} & \textbf{OOD} & \textbf{All} & \textbf{IID} & \textbf{OOD} & \textbf{All} \\
\lvmidrule
\multicolumn{11}{@{}l}{\textbf{Instruction Following Score (IF, 0--100)}} \\
\lvrowrule
WorldScape 2.5-Preview & Joint (RoboDojo fine-tuned) & 34.6 & 11.0 & 22.8 & \multicolumn{3}{c}{\textit{N/A (joint-only)}} & \multicolumn{3}{c}{\textit{N/A (joint-only)}} \\
Motubrain 2.0~\citep{motubrain2026} & Joint (RoboDojo fine-tuned) & 32.0 & 8.9 & 20.4 & \multicolumn{3}{c}{\textit{N/A (joint-only)}} & \multicolumn{3}{c}{\textit{N/A (joint-only)}} \\
\lvrowrule
VPP2 & EEF (RoboDojo fine-tuned) & 32.2 & 9.0 & 20.6 & 12.8 & 6.9 & 9.9 & 9.7 & 5.3 & 7.5 \\
WALL-OSS-1.0-lite & EEF (RoboDojo fine-tuned) & 30.5 & 11.4 & 20.9 & 12.2 & 7.8 & 10.0 & 12.8 & 11.4 & 12.1 \\
Era0 & EEF (RoboDojo fine-tuned) & 19.2 & 6.4 & 12.8 & 6.4 & 6.4 & 6.4 & 7.2 & 2.8 & 5.0 \\
Dream-1-Beta & EEF (API) & 5.0 & 3.1 & 4.1 & 3.6 & 2.8 & 3.2 & 4.4 & 5.0 & 4.7 \\
\lvrowrule
\textbf{Versal (Ours)} & EEF (Pretrained) & \textbf{38.6} & \textbf{17.0} & \textbf{27.8} & \textbf{26.1} & \textbf{16.7} & \textbf{21.4} & \textbf{19.4} & \textbf{12.5} & \textbf{16.0} \\
\lvmidrule
\multicolumn{11}{@{}l}{\textbf{Task Success Rate (SR, \%)}} \\
\lvrowrule
WorldScape 2.5-Preview & Joint (RoboDojo fine-tuned) & 24.8 & 6.5 & 15.6 & \multicolumn{3}{c}{\textit{N/A (joint-only)}} & \multicolumn{3}{c}{\textit{N/A (joint-only)}} \\
Motubrain 2.0~\citep{motubrain2026} & Joint (RoboDojo fine-tuned) & 24.6 & 4.6 & 14.6 & \multicolumn{3}{c}{\textit{N/A (joint-only)}} & \multicolumn{3}{c}{\textit{N/A (joint-only)}} \\
\lvrowrule
VPP2 & EEF (RoboDojo fine-tuned) & 24.1 & 5.9 & 15.0 & 4.4 & 0.6 & 2.5 & 4.4 & 1.7 & 3.1 \\
WALL-OSS-1.0-lite & EEF (RoboDojo fine-tuned) & 20.6 & 6.3 & 13.4 & 5.6 & 2.8 & 4.2 & 6.7 & 3.9 & 5.3 \\
Era0 & EEF (RoboDojo fine-tuned) & 13.7 & 2.2 & 8.0 & 2.8 & 1.7 & 2.2 & 3.9 & 2.8 & 3.3 \\
Dream-1-Beta & EEF (API) & 4.1 & 1.9 & 3.0 & 1.1 & 0.6 & 0.8 & 2.2 & 1.7 & 1.9 \\
\lvrowrule
\textbf{Versal (Ours)} & EEF (Pretrained) & \textbf{28.7} & \textbf{9.3} & \textbf{19.0} & \textbf{13.3} & \textbf{6.1} & \textbf{9.7} & \textbf{12.2} & \textbf{6.1} & \textbf{9.2} \\
\lvbottomrule
\end{tabularx}
\end{table}

%% file: tables/dagger_results.tex
\begin{figure}[!b]
\centering
\begin{minipage}[c]{.341\linewidth}
\lvtabstyle
\begin{tabularx}{\linewidth}{@{}X@{}}
\lvtoprule
\rowcolor{shade}\textbf{Adaptation protocol} \\
\lvmidrule
\textbf{01\quad Zero-shot} \\ Evaluate the pretrained policy. \\
\lvrowrule
\textbf{02\quad Supervised fine-tuning} \\ Use 10 demonstrations per task. \\
\lvrowrule
\textbf{03\quad DAgger} \\ Add 10, 20 or 40 corrections. \\
\lvrowrule
\textbf{04\quad Evaluation} \\ Weight the four tasks equally. \\
\lvbottomrule
\end{tabularx}
\end{minipage}\hfill%
\begin{minipage}[c]{.631\linewidth}
\resizebox{\linewidth}{!}{%
\begin{tikzpicture}[x=1mm,y=.345mm,line join=round,line cap=round,
  every node/.style={font=\sffamily\small,inner sep=0pt,text=muted},
  ours/.style={lvteal,line width=1.2pt},
  piLine/.style={lvterra,line width=1.05pt,dash pattern=on 3.3pt off 1.9pt},
  xrLine/.style={lvblue,line width=.88pt,dash pattern=on 4pt off 1.8pt},
  iwLine/.style={slotpurple,line width=.95pt,densely dotted}]

\def\VersalData{0/0/0/0.0,38.75/15/50/38.8,58.75/40/70/58.8,71.25/65/80/71.3,91.25/85/100/91.3}

\def\PiData{0/0/0/0.0,30/20/45/30.0,33.75/30/45/33.8,50/40/65/50.0,53.75/35/75/53.8}

\def\InternData{0/0/0/0.0,10/0/30/10.0,13.75/0/30/13.8,11.25/0/25/11.3,21.25/0/35/21.3}

\def\XiaomiData{0/0/0/0.0,0/0/0/0.0,0/0/0/0.0,0/0/0/0.0,0/0/0/0.0}

\def\Vm#1{\filldraw[fill=lvteal,draw=white,line width=.35pt] (#1) circle[radius=.95mm];}
\def\Pm#1{\filldraw[fill=lvterra,draw=white,line width=.35pt] ([yshift=1.08mm]#1)--([xshift=1.08mm]#1)--([yshift=-1.08mm]#1)--([xshift=-1.08mm]#1)--cycle;}
\def\Xm#1{\filldraw[fill=white,draw=lvblue,line width=.8pt] ([shift={(-.71mm,-.71mm)}]#1) rectangle ++(1.42mm,1.42mm);}
\def\Im#1{\filldraw[fill=slotpurple,draw=white,line width=.3pt] ([yshift=1mm]#1)--([shift={(-1mm,-.69mm)}]#1)--([shift={(1mm,-.69mm)}]#1)--cycle;}
\foreach \pos/\sty/\markpt/\lab in {1/ours/\Vm/Versal-4B,28/piLine/\Pm/{$\pi_{0.5}$},44/xrLine/\Xm/{Xiaomi-Robotics-1},81/iwLine/\Im/{InternW0-$\Delta$}}{
  \draw[\sty] (\pos,125)--++(7,0) coordinate[midway] (swatch);
  \markpt{swatch}
  \node[anchor=west] at ({\pos+8.5},125) {\lab};}
\node[rotate=90,font=\sffamily\bfseries\small] at (2,50) {Mean success (\%)};
\foreach \v in {0,25,50,75,100}{
  \draw[rulelight!70,line width=.35pt] (12,\v)--(109,\v);
  \node[anchor=east] at (10.4,\v) {\v};}
\draw[muted!75,line width=.43pt] (12,100)--(12,0)--(109,0);
\foreach \idx/\lab in {0/Zero-shot,1/10 SFT,2/+10,3/+20,4/+40}{
  \node at ({20+19*\idx},-9) {\lab};
  \ifnum\idx>1 \node at ({20+19*\idx},-18) {DAgger};\fi}
% Offset the markers slightly to separate ranges within each training setting.
\foreach \series/\prefix/\dx/\dz in {
  \VersalData/V/0/-.95,\PiData/P/1.65/.95,
  \InternData/I/-1.65/2.85,\XiaomiData/X/0/-2.85}{
  \edef\taskvalues{\series}
  \foreach \val/\lo/\hi/\lbl [count=\i from 0] in \taskvalues {
    \pgfmathsetmacro{\xc}{20+19*\i+(\i==0 ? \dz : \dx)}
    \coordinate (\prefix\i) at (\xc,\val);
    \coordinate (\prefix L\i) at (\xc,\lo);
    \coordinate (\prefix H\i) at (\xc,\hi);}}
% Xiaomi-Robotics-1 has zero range throughout.
\foreach \col/\pt/\opacityBand in {slotpurple/I/.085,lvterra/P/.12,lvteal/V/.13}{
  \fill[\col,opacity=\opacityBand]
    (\pt H0)--(\pt H1)--(\pt H2)--(\pt H3)--(\pt H4)--
    (\pt L4)--(\pt L3)--(\pt L2)--(\pt L1)--(\pt L0)--cycle;
  \foreach \i in {1,...,4}
    \draw[\col,line width=.46pt]
      (\pt L\i)--(\pt H\i)
      ([xshift=-.74mm]\pt L\i)--([xshift=.74mm]\pt L\i)
      ([xshift=-.74mm]\pt H\i)--([xshift=.74mm]\pt H\i);}
\foreach \sty/\pt/\symb in {xrLine/X/\Xm,iwLine/I/\Im,piLine/P/\Pm,ours/V/\Vm}{
  \draw[\sty] (\pt0)--(\pt1)--(\pt2)--(\pt3)--(\pt4);
  \foreach \i in {0,...,4} {\symb{\pt\i}}}
\foreach \val/\lo/\hi/\lbl [count=\i from 0] in \VersalData {
  \node[font=\sffamily\bfseries\small,text=lvteal] at ([yshift={2.85mm+1mm*(\i==1)}]VH\i) {\lbl};}
\foreach \series/\pt/\col in {\PiData/P/lvterra,\InternData/I/slotpurple,\XiaomiData/X/lvblue}{
  \edef\taskvalues{\series}
  \foreach \val/\lo/\hi/\lbl [count=\i from 0] in \taskvalues {
    \ifnum\i=4
      \node[font=\sffamily\bfseries\small,text=\col,fill=white,inner sep=.35mm,anchor=west]
        at (100,\val) {\lbl};
    \fi}}
\end{tikzpicture}}
\end{minipage}
\vspace{2mm}
\caption{\textbf{Few-shot adaptation of Versal-4B on YAM.} Points show the unweighted mean success rate across four precision tasks. Shaded bands and error bars span the lowest and highest task success rates. We ran 20 trials per model, task, and setting. With 40 corrections per task, \mbox{Versal-4B} reaches 91.3\% versus 53.8\% for $\pi_{0.5}$.}
\label{fig:vf09}
\end{figure}

%% file: sections/04_related.tex
\FloatBarrier
\section{Related Work}
\label{sec:related}

\subsection{Generalist policies and cross-embodiment action representations}
Pooling demonstrations across robots can improve performance on individual platforms~\citep{openx2024} and provide a starting point for adapting a policy to new sensors and action spaces~\citep{octo2024}.
A central question for transfer is which aspects of a demonstrated motion a new robot can reproduce.
Generalist multimodal robot policies can predict discrete action tokens autoregressively~\citep{openvla2024,galaxea05_2026} or generate continuous action chunks through flow matching~\citep{pi0_2024,flowmatching2023}, and recent generalist foundation models scale heterogeneous multi-robot corpora via cross-source alignment~\citep{qwenrobotmanip2026}, unified autoregressive reasoning-and-action streams~\citep{galaxea05_2026}, diverse multimodal context conditioning~\citep{pi07_2026}, and action-native long-horizon pretraining~\citep{pi1_2026}.
Regardless of architecture, the physical meaning of each prediction depends critically on the action space.
Two arms with different kinematics can trace the same path with their grippers even when their joint trajectories differ substantially, so joint-space policies~\citep{act2023} must absorb these morphological differences directly.
Expressing target poses relative to the gripper's initial pose enables transfer from handheld demonstrations across arms~\citep{umi2024}, while recent camera-centric formulations unify large-scale open-source corpora by anchoring actions directly in camera coordinate frames~\citep{camx2027}.
Building on this camera-centric view, Versal defines a shared fingertip tool center point across all corpora and expresses its future trajectory simultaneously in both head- and wrist-camera frames frozen at chunk start, eliminating embodiment-specific joint channels while preserving fine wrist-view dexterity.

\subsection{Steerable policies, hierarchical control, and robot-use agents}
A robot can grasp an object securely and still cover the surface its other arm needs to reach; this coupling between steps makes contact geometry and motion manner part of the plan.
Language-guided planners can select feasible skills that advance a goal~\citep{saycan2022}, revise plans from observed outcomes~\citep{innermonologue2023}, communicate decisions to a separate low-level controller via short instructions~\citep{palme2023,rt1_2023}, and incorporate live user feedback during execution~\citep{hirobot2025}.
To reconcile slow VLM semantics with reactive continuous control, hierarchical architectures decouple a low-frequency VLM understanding backbone from a high-frequency vision-based execution module to cut latency on dynamic tasks~\citep{hirt2024}, while unified steerable policies internalize subtask reasoning or rich context conditioning within a single model~\citep{pi05_2025,pi07_2026,pi1_2026,galaxea05_2026}; even so, coarse directives such as \emph{lift the object} leave grasp location, approach direction, and execution manner underspecified when fine bimanual or contact-rich coordination is required.

In parallel, an increasingly active robot-use agent (RUA) paradigm lets reasoning VLMs drive robots directly---from programmatic skill synthesis~\citep{codeaspolicies2023} and zero-shot direct waypoint control with frontier multimodal models~\citep{gpt6astra2026,gptpolicy2026} to large-scale simulation reinforcement learning that post-trains open-weight reasoning VLMs for native robot control~\citep{pear2026}.
Although effective for open-vocabulary semantic reasoning, current RUA pipelines built on compact VLMs ($<27\text{B}$ parameters) remain unsatisfactory on fine-grained contact-rich manipulation and tasks requiring complex continuous motion modes beyond pick-and-place, while demanding substantial compute and simulation engineering for embodied post-training; conversely, direct step-by-step control with frontier-scale VLMs suffers from high inference latency and limited closed-loop cadence.
Pairing a frontier-scale VLM as an asynchronous agentic orchestrator and precision backstop with a strongly language-steerable low-level policy (Versal) offers a stronger division of labor, simultaneously achieving zero-shot semantic generalization, broader non-pick-and-place skills, and high-cadence reactive control, while verified execution corrections naturally supervise policy improvement following DAgger~\citep{dagger2011}.

%% file: sections/05_conclusion.tex
\section{Conclusion}
\label{sec:conclusion}

This report investigates whether pre-training alone can yield a generalist manipulation policy that humans and AI agents can deploy directly across different robots and steer through natural language. We present Versal as a step toward such a universal action interface, built on the principle that a policy should distinguish behaviors that users wish to control while abstracting away differences in how individual robots execute the same action. In our grounded pre-training framework, fine-grained descriptions distinguish different action modes, while a shared representation of fingertip motion in calibrated head and wrist camera frames allows robots with different kinematics to learn from demonstrations of the same grasp.

Several findings from this work carry implications beyond the specific system we describe. First, our results suggest that pre-training can support direct deployment across embodiments, leaving post-training primarily for the acquisition and refinement of specialized skills. A single Versal checkpoint, pre-trained on over 21,000 hours of demonstrations drawn exclusively from public robot datasets, transferred to several previously unseen robots without fine-tuning. On YAM, we further adapted Versal-4B to four precision tasks using ten demonstrations per task and substantially improved performance through targeted human corrections. Second, our evaluation on VersalScope reveals that policies with comparable performance on familiar instructions can differ considerably in their ability to follow novel ones. We believe that a more faithful measure of language steerability comes from varying the instruction while holding the scene fixed and evaluating the resulting trajectories separately from task completion. Third, our experiments with Astra suggest that fine-grained language control offers a practical means of coordinating reasoning and action. On RoboDojo, delegating high-frequency control to Versal while Astra continued to plan and monitor execution increased the episode completion rate and reduced mean execution time relative to Astra alone.

Looking forward, we return to a question that drew many of us to robotics in the first place. What would it take for robots to step into the shoes of human?
For years, many of us believed that the key lay in giving robots greater powers of reasoning, yet today’s agentic systems have already inherited a remarkable wealth of knowledge from humanity’s collective experience.
Perhaps much of what remains lies in the countless skills that human experts spend years mastering, many of which are called upon only in rare but consequential moments.
With Versal, we hope to lay the foundations for the accumulation of such skills, giving agents a common starting point for skill acquisition, an efficient path toward specialization, and a means of passing acquired skills from one robot to another.

%% file: sections/06_contributors.tex
\phantomsection
\section*{Contributors}
\label{sec:contributors}
\addcontentsline{toc}{section}{Contributors}

\begin{description}[leftmargin=0pt, labelsep=0.6em, itemsep=3.5pt, topsep=2pt]
  \item[\textbf{Core Contributors}]
    Jianke Zhang\textsuperscript{*,$\star$}, Gu Zhang\textsuperscript{*,$\star$}, Ye Wang\textsuperscript{*}, Jinlong Wu\textsuperscript{*}, Zhen Wei, Xiangbin Wei, Boyan Xing, Pengzhen Ma, Yongkun Yang, Yuzheng Chen\textsuperscript{\dag}, Zixuan Hu\textsuperscript{\dag}, Yucheng Hu\textsuperscript{\dag}
  \item[\textbf{Contributors}]
    Yuqi Chen, Haozhe Zhang, Zirui Zou, Dongxiao Li, Yanzhen Fu, Yang Yang, Fan Liu, Rui Li, Yibo Ma, Jun Wang, Qiwen Zhang, Xianliang Wu
\end{description}

\vspace{2pt}
\noindent{\sffamily\sz{8.0}{10.2}\color{muted}\textsuperscript{*}Equal contribution.\qquad\textsuperscript{$\star$}Project leads.\qquad\textsuperscript{\dag}Corresponding authors.}

%% file: sections/A.tex
\FloatBarrier
\section{Open-Source Corpus Catalog, Calibration, and Pipeline Specification}
\label{app:protocol}
Table~\ref{tab:data-inventory} provides the open-source dataset catalog underlying the embodiment and sensor distributions in Section~\ref{sec:method-data} (Figure~\ref{fig:vf-corpus}), and Table~\ref{tab:alignment-plan} summarizes the four-stage Versal Data Pipeline specification. All sources are drawn exclusively from publicly available datasets without proprietary in-house post-training data. Every source underwent automated quality filtering, idle/habit pruning, and multimodal re-captioning through the Versal Data Pipeline, so the reported hours (21,445.7\,h total, counting unique physical trajectories once across dual-granularity caption views) reflect only the final post-cleaning, post-filtering scale retained for training (excluding raw pre-cleaning hours). Because certain public datasets exhibit lower annotation fidelity or weaker task quality, we report our quality-aware sampling weights alongside retained hours, assigning lower-quality sources substantially smaller sampling weights than square-root-of-hours ($\sqrt{H}$) scaling.

\input{tables/data_inventory}
\FloatBarrier

Table~\ref{tab:alignment-plan} summarizes the processing mechanisms and geometric verification criteria across all four stages of the Versal Data Pipeline, including rigid-kinematics $\text{lag}{=}1$ synchronization, human-confirmed shared fingertip TCP offsets ($\delta_{\text{tcp}}$), calibrated wrist-camera transforms ($T_{\text{camera}\leftarrow\text{tcp}}$, $K_{\text{wrist}}$), atomic mixed-granularity annotation, and cross-source velocity normalization.

\input{tables/alignment_plan}
\FloatBarrier

%% file: tables/data_inventory.tex
\begin{table}[!ht]
\centering
\caption{\textbf{Open-source dataset catalog, post-cleaning curated hours, sampling weights, and citations (Versal Data Pipeline).} All sources underwent automated quality filtering, idle/habit pruning, and multimodal re-captioning; reported \textbf{Hours} reflect only the final post-cleaning retained scale (21,445.7\,h total). \textbf{Arms}: 1A = single-arm, Bi = bimanual. \textbf{View}: Static = fixed primary camera, Moving = mobile-base/active-head/UMI (chunk actions anchored to frozen frame-0 camera frame). \textbf{Wrist}: calibrated wrist camera(s). \textbf{Weight}: combined normalized training share (\%); lower-quality sources receive sampling weights substantially below $\sqrt{H}$ scaling.}\label{tab:data-inventory}
\lvtabstyle
\scriptsize
\setlength{\tabcolsep}{4pt}
\renewcommand{\arraystretch}{1.07}
\begin{tabularx}{\linewidth}{@{}>{\RaggedRight\arraybackslash}p{.29\linewidth}>{\RaggedRight\arraybackslash}Xcccrr@{}}
\lvtoprule
\rowcolor{shade}\textbf{Dataset Family} & \textbf{Representative Embodiment(s)} & \textbf{Arms} & \textbf{View} & \textbf{Wrist} & \textbf{Hours} & \textbf{Weight} \\
\lvmidrule
Simulation Data~\citep{interndata_a1_2025,internvla_m1_2025,molmobot2026,smart2026,robocasa365_2026,ebench2026,libero2023,liberoplus2025,robodojo2026,robotwin2_2025} & ARX Lift-2, Split ALOHA, Franka FR3/Panda, AgiBot G1, R1 Pro, RM75, AC1, ARX X5, YAM& 1A/Bi & Mixed & Mixed & 8,272.0 & 22.9\% \\
ABC-YAM~\citep{abc_yam_2026} & I2RT YAM & Bi & Static & Yes & 3,258.5 & 23.9\% \\
HiFi-UMI~\citep{hifiumi2026} & Dual Handheld UMI & Bi & Moving & Yes & 2,122.3 & 1.4\% \\
HY-Embodied\citep{hy_embodied_2026} & Hy-UMI & Bi & Static & Yes & 1,731.3 & 6.3\% \\
FineArt~\citep{fineart2026} & Trossen WidowX AI & Bi & Static & Yes & 1,211.9 & 2.7\% \\
OpenNeo~\citep{openneo2026} & ARX X5, UR5/UR5e, Flexiv, ALOHA & 1A/Bi & Static & Yes & 1,173.2 & 8.1\% \\
RoboChallenge (Table30)~\citep{robochallenge2025} & AgileX ALOHA & Bi & Static & Yes & 667.1 & 4.7\% \\
MolmoAct2~\citep{molmoact2_2026} & I2RT YAM & Bi & Static & Yes & 647.1 & 4.6\% \\
Galaxea Open-World~\citep{galaxea2025} & Galaxea R1 Lite (Mobile) & Bi & Moving & Yes & 508.4 & 0.7\% \\
AgiBot World~\citep{agibot2025} & AgiBot G1, G2A (Mobile) & Bi & Moving & Yes & 436.9 & 4.1\% \\
Open X-Embodiment~\citep{openx2024,rt1_2023,bridgedata2023} & Everyday Robot, WidowX 250, Franka, UR5, Jaco 2, xArm & 1A & Static & Mixed & 338.9 & 1.9\% \\
RoboMIND 1.0/2.0~\citep{robomind2024,robomind2_2025} & AgileX, Franka FR3/Panda, UR5e & 1A/Bi & Static & Mixed & 321.8 & 4.2\% \\
MotusBrain~\citep{motubrain2026} & Astribot S1 (Mobile) & Bi & Moving & Yes & 264.6 & 3.2\% \\
DROID~\citep{droid2024} & Franka Panda & 1A & Static & Yes & 222.9 & 3.6\% \\
RoboCoin~\citep{robocoin2025} & AgileX Cobot Magic, AlphaBot 2 & Bi & Static & Yes & 192.0 & 4.3\% \\
RDT-1B Public~\citep{rdt1b2025} & AgileX ALOHA & Bi & Static & Yes & 33.1 & 0.7\% \\
RoboValue (Real \& Sim)~\citep{robovalue2026} & AgiBot G2, ARX X5 & Bi & Static & Yes & 21.9 & 1.2\% \\
GiT (Real/Sim/UMI)~\citep{git2026} & AgileX PiperX / UMI & Bi & Static & Yes & 15.4 & 1.1\% \\
OpenLoong~\citep{openloong2025} & AgiBot A2-D & Bi & Static & Yes & 6.4 & 0.4\% \\
\lvmidrule
\textbf{Total Curated Open-Source Corpus} &  & \textbf{1A/Bi} & \textbf{Mixed} & \textbf{95.6\%} & \textbf{21,445.7} & \textbf{100.0\%} \\
\lvbottomrule
\end{tabularx}
\end{table}

%% file: tables/alignment_plan.tex
\begin{table}[!ht]
\centering
\caption{\textbf{Four-stage Versal Data Pipeline specification.} Every included corpus is open-source, standardized into rigid-kinematics $\text{lag}{=}1$ trajectories, calibrated to a shared fingertip TCP with consistent rotation directions across both head and wrist cameras, annotated at atomic mixed granularity, and velocity-aligned.}\label{tab:alignment-plan}
\lvtabstyle
\scriptsize
\renewcommand{\arraystretch}{1.12}
\begin{tabularx}{\linewidth}{@{}>{\RaggedRight\arraybackslash}p{.23\linewidth}>{\RaggedRight\arraybackslash}p{.23\linewidth}>{\RaggedRight\arraybackslash}X@{}}
\lvtoprule
\rowcolor{shade}\textbf{Pipeline Stage} & \textbf{Core Mechanism} & \textbf{Produced Annotations \& Verification Criteria} \\
\lvmidrule
\textbf{I. Video--State Sync \& Rigid Cleaning} & Video cleaning, $\text{lag}{=}1$ sync \& jump repair & Corrupted/dropped video frames removed; video--state tightly synchronized; purely rigid trajectories ($\text{lag}{=}1$, distinct state/action); kinematic spikes \& rotation wraps repaired \\
\lvrowrule
\textbf{II. Dual-Camera Calib, Shared TCP \& EEF} & URDF temporal PnP + optimization + training-time tuning & Head ($K_{\text{head}}, T_{\text{cam}\leftarrow\text{base}}$) and wrist ($K_{\text{wrist}}, T_{\text{camera}\leftarrow\text{tcp}}$) intrinsics/extrinsics; 100\% human-confirmed shared fingertip TCP ($\delta_{\text{tcp}}$); consistent cross-dataset positive rotation directions; on-the-fly TCP \& wrist-cam fine-tuning ($SO(3)\le 10^{-4}$); moving primary viewpoints anchored to the frozen chunk-frame-0 camera frame ($T_{\text{cam}_0\leftarrow\text{base}}$) into 38D dual-frame TCP EEF \\
\lvrowrule
\textbf{III. Atomic Segmentation \& Mixed Captioning} & Hybrid rule/VLM cuts + proprietary MLLM & Pick / pick-and-place atomic clips; mixed fine/coarse captions describing viewpoint changes, motion modes, state transitions, speed, outcome, and manner adverbs (general language alternative to RECAP~\citep{recap2025} with random-mask CFG); idle \& collector habits pruned \\
\lvrowrule
\textbf{IV. Idle Trimming \& Velocity Normalization} & $q_{99}$ resampling + $q_{01}$--$q_{99}$ scaling & Residual idle margins trimmed; all native 15--62\,Hz datasets aligned uniformly to $q_{99}\!\in\![0.015, 0.025]$\,m/step, harmonizing the identical step-size expectation of head- and wrist-camera relative EEF for stable convergence \\
\lvbottomrule
\end{tabularx}
\end{table}

%% file: sections/B_uam_arch.tex
\FloatBarrier
\section{UAM Architecture, Attention Mask, Single-Pass Gen Expert, and Inference Optimization}
\label{app:uam-arch}

This appendix documents the Mixture-of-Transformers (MoT) expert routing, block-wise attention mask, and single-pass Generation (Dorsal) Expert formulation adopted from the UAM framework~\citep{uam2026} inside Versal-16B, the 2-expert layout of Versal-4B and Versal-9B, and the deployment inference optimization stack underlying Table~\ref{tab:infer-latency}.

\begin{figure}[!ht]
\centering
\includegraphics[width=0.96\linewidth]{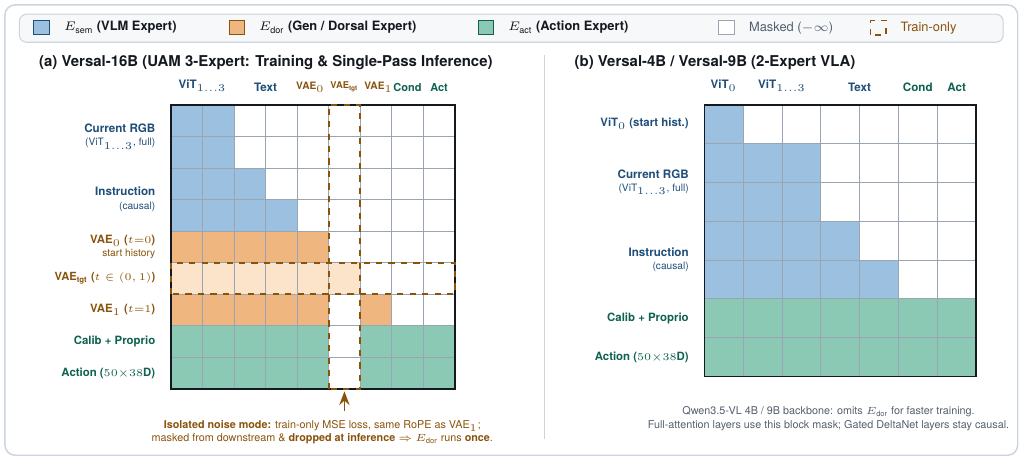}
\caption{\textbf{MoT expert routing and block-wise attention masks for Versal-16B and Versal-4B/9B.} \textbf{(a)~Versal-16B (UAM 3-expert framework~\citep{uam2026}):} current multi-view ViT tokens and causal instructions route to $E_{\text{sem}}$; clean subtask-start VAE latents ($\text{VAE}_0$, $t{=}0$) and future-goal VAE blocks route to $E_{\text{dor}}$; calibration tokens, 20D proprioception, and 50-step noisy action chunks route to $E_{\text{act}}$. During training, $\text{VAE}_{\text{tgt}}$ ($t\!\in\!(0,1)$) uses an isolated \emph{noise} attention mode (white masked column) invisible to $\text{VAE}_1$ ($t{=}1$) and $E_{\text{act}}$; at inference, $\text{VAE}_{\text{tgt}}$ is omitted and $E_{\text{dor}}$ executes only once. \textbf{(b)~Versal-4B / Versal-9B (2-expert Qwen3.5-VL):} omits $E_{\text{dor}}$ and prepends the single-frame subtask-start history image directly to $E_{\text{sem}}$ (Qwen3.5-VL hybrid Gated DeltaNet + Full Attention) before $E_{\text{act}}$.}\label{fig:vf-uam-mask}
\end{figure}

\subsection{Three-expert MoT routing and attention mask}
Inside UAM~\citep{uam2026}, all tokens share layer-wise multi-head self-attention while keeping modality-specialized QKV projections, normalizations, and FFNs across three experts: \emph{(i)}~the Semantic VLM Expert ($E_{\text{sem}}$, initialized from BAGEL's understanding expert~\citep{bagel2025}) processes current multi-view ViT tokens (bidirectional within each view) and causal text instructions; \emph{(ii)}~the Generation / Dorsal Expert ($E_{\text{dor}}$, initialized from BAGEL's generation expert) processes FLUX~VAE visual-dynamics tokens to absorb visuomotor cues without overwriting $E_{\text{sem}}$'s semantics; and \emph{(iii)}~the Action Expert ($E_{\text{act}}$, dense AdaLN flow-matching blocks) processes camera calibration tokens, 20D proprioception, and 50-step noisy action chunks in one bidirectional block over the cached multimodal prefix. Versal-4B and Versal-9B (Figure~\ref{fig:vf-uam-mask}b) omit $E_{\text{dor}}$ and prepend the subtask-start image directly to $E_{\text{sem}}$, applying the same block visibility on full-attention layers while keeping Gated DeltaNet layers causal.

\subsection{Single-pass Generation Expert in training and inference}
Running multi-step visual diffusion (20--50 steps) inside $E_{\text{dor}}$ at every control tick would make closed-loop control prohibitively slow. Adopting UAM's single-step visual-dynamics mechanism~\citep{uam2026}, Versal-16B eliminates iterative image denoising with zero train--test mismatch via a dual-block future-VAE layout (Figure~\ref{fig:vf-uam-mask}a):
\begin{itemize}
  \item \textbf{Training (isolated visual-dynamics supervision + parallel $t{=}1$ conditioning):} Immediately after the clean subtask-start frame $\text{VAE}_0$ ($t{=}0$, \emph{full} mode), two subtask-end VAE blocks share the exact same rotary positional index (zero position advance on the target block): \emph{(1)}~the \emph{supervised target} $\text{VAE}_{\text{tgt}}$ ($t\!\in\!(0,1)$) receives flow-matching velocity MSE loss to train $E_{\text{dor}}$ under an isolated \emph{noise} attention mode---attending to $E_{\text{sem}}$, $\text{VAE}_0$, and itself, but strictly masked out from all downstream tokens (white column in Figure~\ref{fig:vf-uam-mask}a); and \emph{(2)}~the \emph{single-pass conditioning block} $\text{VAE}_1$ ($t{=}1$, pure Gaussian noise, zero visual loss, \emph{full} mode) runs a single forward pass through $E_{\text{dor}}$. Because $\text{VAE}_{\text{tgt}}$ is invisible to both $\text{VAE}_1$ and $E_{\text{act}}$, the Action Expert is trained solely on $E_{\text{sem}}$, clean $\text{VAE}_0$, and the one-shot $E_{\text{dor}}$ features of $\text{VAE}_1$.
  \item \textbf{Inference (one-shot $E_{\text{dor}}$ pass + fast 10-step action denoising):} At deployment, $\text{VAE}_{\text{tgt}}$ is dropped completely. For each new observation, $E_{\text{dor}}$ executes strictly once on $\text{VAE}_0$ ($t{=}0$) and pure-noise $\text{VAE}_1$ ($t{=}1$) to populate the shared visual-dynamics KV cache alongside $E_{\text{sem}}$'s prefix. $E_{\text{act}}$ then executes 10-step Euler flow-matching integration over only the compact calibration, proprioception, and 50-step action tokens against the frozen KV cache---avoiding iterative image generation entirely while matching training conditioning exactly.
\end{itemize}

\FloatBarrier
\subsection{Inference optimization}
\label{app:infer-opt}
Versal refines a $50\times38$ action chunk in ten Euler steps. Only the noisy actions and timestep change between steps. We compute the observation and instruction prefix once per request and reuse its state throughout the action loop. Table~\ref{tab:infer-latency} groups the optimizations below into cumulative stages.

\textbf{Graph replay and visual context.} We capture vision encoding, prefix computation, and the action loop as CUDA graphs for each input layout. Before replay, we refresh the images, measured state, wrist calibration, action mask, and noise. Versal-4B and 9B pack four images in training order (subtask-start head, current head, right wrist, left wrist) and restrict attention to each view. We share the image computation before appending the instruction. The conditioned and text-free branches retain separate attention keys and values, convolution histories, and Gated DeltaNet states.

\textbf{Action kernels in Versal-4B and 9B.} Six tokens encode the 20-dimensional state and camera geometry. Together with 50 action tokens they form a $56\times1{,}024$ matrix per branch. We group compatible projections, process all 56 rows in one Gated DeltaNet chunk, and specialize normalization and rotary embedding kernels. We precompute timestep projections for the fixed schedule. The final stage moves image resizing to the GPU, tunes matrix multiplication tiles for the observed shapes, fuses gates with adjacent operations, and overlaps independent gate projections with convolution and recurrent updates on separate CUDA streams.

\textbf{Dense action decoding in Versal-16B.} UAM uses three current ViT views and a separate VAE pathway. The native sampler already uses a single generation pass. We move FP32 VAE encoding from CPU to GPU and capture the computation in graphs. All six conditioning tokens and all 50 action tokens use the Action Expert, so dense attention and feed-forward layers can replace per-layer scatter and gather operations. We fuse normalization kernels and compute AdaLN modulation once per timestep and layer for all tokens.

\textbf{Reusing and batching work in Versal-16B.} For repeated images within a request, we reuse VAE distribution parameters and draw independent samples. We precompute each layer's time projections for the fixed Euler schedule. Finally, we prefetch image transforms and batch prefix projections with compatible matrix dimensions. Attention remains segmented, text masks remain causal, and each CFG branch keeps its own cache. The last prefix layer produces only the keys and values needed for action decoding. Fused gated residual updates retain intermediate BF16 rounding.

\textbf{Batched guidance.} At scale $s=1$ we evaluate only the conditioned velocity $v_c$ and set $X_{k+1}=X_k-\Delta t_k v_c$. At $s>1$ we replace two sequential Action Expert calls with one batched call on two copies of the same noisy chunk $X_k$. Each branch reads its own prefix with its own length and attention mask. Given the text-free velocity $v_u$ and the mask $M$ selecting the active channels of each action token, we clip the guided update to the conditioned velocity norm on those channels,
\[
g=v_u+s(v_c-v_u),\qquad
M X_{k+1}=M X_k-\Delta t_k\,M g\,\min\!\left(1,\frac{\lVert M v_c\rVert_2}{\lVert M g\rVert_2+10^{-8}}\right).
\]
Inactive channels follow the noise schedule and return to their default values at the end of sampling.
\FloatBarrier

%% file: sections/C.tex
\FloatBarrier

\subsection{Multilingual and format-robustness task protocols and prompts}
\label{app:a2-prompts}
To prevent visual shortcutting during the multilingual and format-robustness evaluation (Section~\ref{sec:exp-ablation-a2}), every trial is conducted on a cluttered tabletop containing multiple distractor objects (differing in category, color, and position), with randomized target placement across 20 trials per task under each of the six language conditions (60 trials per format):
\begin{enumerate}
  \item \textbf{Task 1 --- Right-arm bread placement into blue bowl:} The scene contains bread alongside multiple food/tabletop distractors and multiple containers of different colors; the robot must actuate specifically the right arm, grasp the bread, and release it stably inside the blue bowl.
  \item \textbf{Task 2 --- Bimanual left-to-right black pen handover:} The scene contains a black pen among cluttered stationery/tabletop distractors; the robot must grasp the black pen with the left arm, lift it cleanly, and hand it over to the right arm without dropping it.
  \item \textbf{Task 3 --- White whiteboard eraser left-to-right push:} The scene contains a white whiteboard eraser positioned on the left region of the table amidst distractor items; the robot must make contact with the eraser and push it smoothly to the right side of the tabletop.
\end{enumerate}

\begin{figure}[!ht]
\centering
\includegraphics[width=\linewidth]{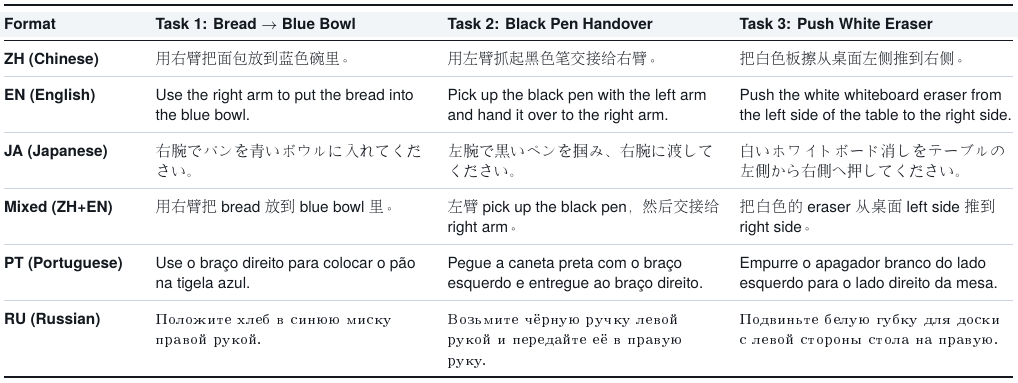}
\caption{\textbf{Exact translated and code-switched prompts used in Section~\ref{sec:exp-ablation-a2}.} Semantically identical natural-language instructions issued directly to the pretrained Versal checkpoint without translation or prompt-specific fine-tuning across Chinese (ZH), English (EN), Japanese (JA), Chinese--English mixed (Mixed), Portuguese (PT), and Russian (RU).}\label{fig:vf-a2-prompts}
\end{figure}

Figure~\ref{fig:vf-a2-prompts} lists the exact semantically equivalent prompts issued across all six linguistic formats (Chinese, English, Japanese, Chinese--English mixed, Portuguese, and Russian).

\FloatBarrier

\subsection{Action-space ablation task protocols}
\label{app:a3-protocol}
The single-embodiment YAM action-space ablation (Section~\ref{sec:exp-ablation-a3}) evaluates every trained output head under identical hardware calibration, camera framing, and reset procedures across two benchmarks:
\begin{enumerate}
  \item \textbf{General Pick (Semantic Grounding, 40 trials):} A cluttered tabletop populated with multiple distractor objects spanning 10 distinct semantic target categories (4 trials per object category, 40 trials total per evaluated action head). Each trial instructs the robot to pick a single named target object; success requires grasping and lifting the exact specified object without selecting a distractor.
  \item \textbf{Pen Handover (Fine Precision, 20 trials):} A clean tabletop without distractors containing a thin pen (20 trials per evaluated action head). Success requires precisely grasping the thin pen barrel with one arm and cleanly transferring it to the opposite arm's gripper without dropping it.
\end{enumerate}

%% file: sections/dojoscope_appendix.tex
\FloatBarrier
\section{VersalScope Atomic Task Catalog (360 Subtasks Across 42 Scenes)}
\label{app:dojoscope-gallery}
\begin{figure}[!ht]
\centering
\includegraphics[page=1,width=0.88\linewidth]{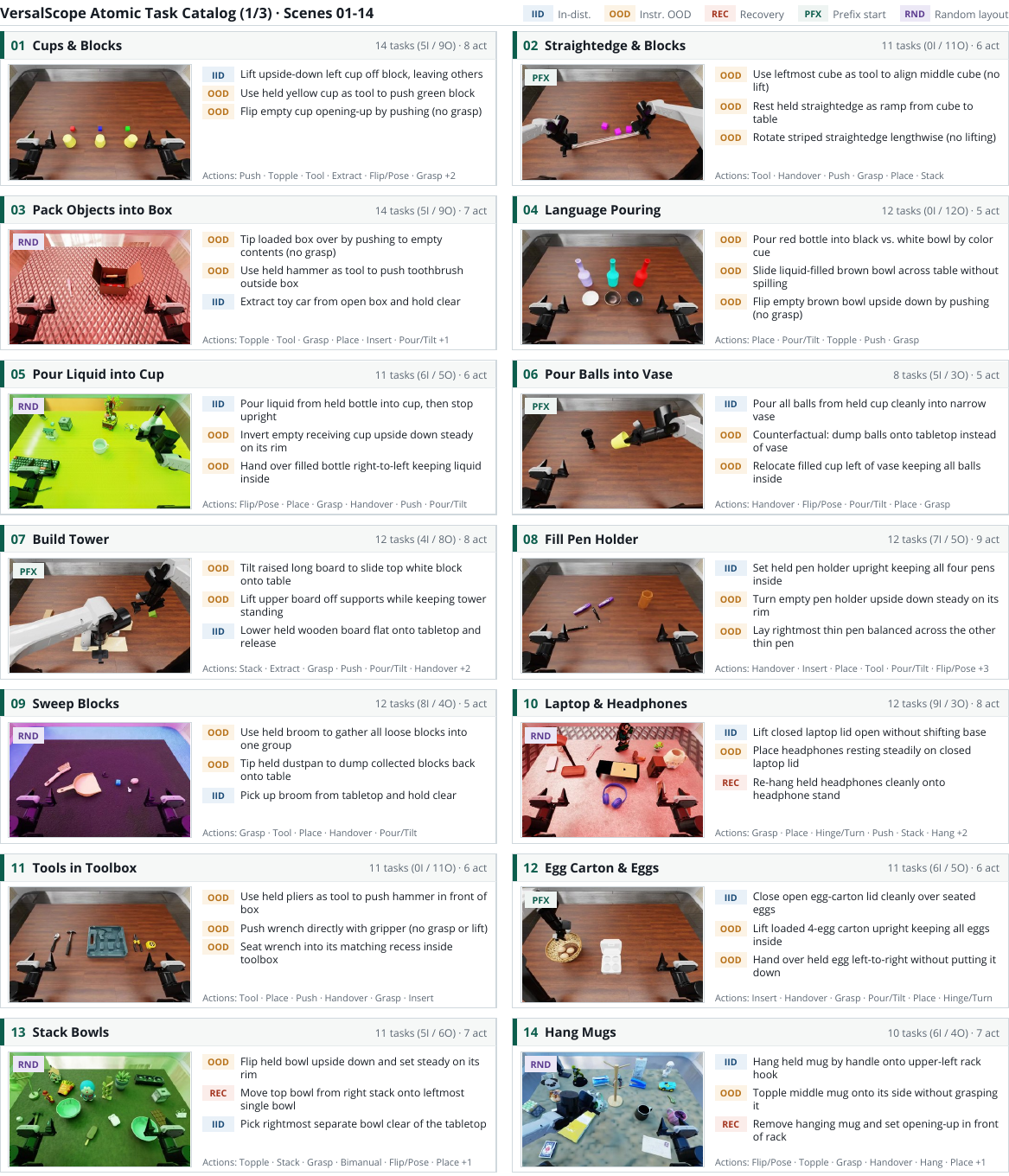}
\caption{\textbf{VersalScope atomic task catalog (1/3, Scenes 01--14).} Tool use, non-prehensile pushing, counterfactual pouring, and multi-mode tabletop operations. Each card reports total subtasks (IID / OOD), distinct action types, start-state mode (\texttt{PFX}, \texttt{RND}, \texttt{REC}), and three contrasting atomic directives.}\label{fig:dojoscope-appendix-p1}
\end{figure}

Figures~\ref{fig:dojoscope-appendix-p1}--\ref{fig:dojoscope-appendix-p3} catalog all 42 refactored RoboDojo scenes in VersalScope (Section~\ref{sec:exp-atomic}). Unlike native RoboDojo, which pairs each scene with a single fixed long-horizon episode, VersalScope decomposes each scene into 4--14 memory-free atomic subtasks spanning up to 9 distinct action types (360 total: 180 IID and 180 Instruction-OOD, including 47 error-recovery starts, 31 same-scene counterfactual pairs, and 83 subtasks on native \texttt{random} layouts). Each card pairs a representative refactored start view (\texttt{RND} domain-randomized layout, \texttt{PFX} mid-stage physical-prefix start, \texttt{REC} error-recovery state, or clean initial view) with three contrasting atomic directives and the scene's covered action categories.

\FloatBarrier

\begin{figure}[!ht]
\centering
\includegraphics[page=2,width=0.95\linewidth]{figures/dojoscope_appendix_gallery.pdf}
\caption{\textbf{VersalScope atomic task catalog (2/3, Scenes 15--28).} Precision insertion, articulated mechanisms, deformable cloth, error recovery, and bimanual coordination across contrasting IID, Instruction-OOD, and recovery directives.}\label{fig:dojoscope-appendix-p2}
\end{figure}
\FloatBarrier

\begin{figure}[!ht]
\centering
\includegraphics[page=3,width=0.95\linewidth]{figures/dojoscope_appendix_gallery.pdf}
\caption{\textbf{VersalScope atomic task catalog (3/3, Scenes 29--42).} Rolling and upright recovery, sorting, symbolic board tasks, domain-randomized T-block counterfactuals, and dynamic conveyor interception and stopping.}\label{fig:dojoscope-appendix-p3}
\end{figure}
\FloatBarrier